\RequirePackage{fix-cm}
\documentclass[10pt,twocolumn,letterpaper]{article}
\PassOptionsToPackage{table}{xcolor}
\usepackage[pagenumbers]{cvpr}
\makeatletter
\patchcmd{\@maketitle}{\vskip .375in}{\vskip .15in}{}{\PackageError{arxiv}{Title top patch failed}{}}
\patchcmd{\@maketitle}{\vspace*{24pt}}{\vspace*{8pt}}{}{\PackageError{arxiv}{Title gap patch failed}{}}
\patchcmd{\@maketitle}{\vspace*{12pt}}{\vspace*{3pt}}{}{\PackageError{arxiv}{Title bottom patch failed}{}}
\makeatother

\usepackage{adjustbox}
\usepackage[table]{xcolor}
\usepackage{subcaption}
\definecolor{sh_gray}{rgb}{0.84,0.84,0.84}
\definecolor{sh_gray2}{rgb}{1,0.89,0.75}
\definecolor{color2}{RGB}{235,242,248}
\definecolor{color3}{rgb}{0.95,0.95,0.95}
\definecolor{color4}{rgb}{0.96,0.96,0.86}
\definecolor{color5}{rgb}{0.90,0.90,0.90}

\usepackage{booktabs}
\usepackage{array}
\usepackage{tabularx}
\usepackage{multirow}
\usepackage{hhline}
\usepackage{xcolor}
\usepackage{tikz}
\usepackage{algorithm}
\usepackage{algpseudocode}

\usepackage{graphicx}

\newcount\arxivStandardClubPenalty
\arxivStandardClubPenalty=\clubpenalty
\AddToHookNext{shipout/after}{\global\clubpenalty=\arxivStandardClubPenalty}
\definecolor{cvprblue}{rgb}{0.21,0.49,0.74}
\usepackage[breaklinks,colorlinks,allcolors=cvprblue]{hyperref}
\def\confName{CVPR}
\def\confYear{2027}

\title{LoCoFlow: Global Context-Guided Generative Flow Model\\ for High-Resolution Local Motion Deblurring}

\author{
Jue Gong\textsuperscript{1,}\thanks{Equal contribution.} \quad Zihan Zhou\textsuperscript{1,}\footnotemark[1] \quad Jingkai Wang\textsuperscript{1} \quad Zheng Chen\textsuperscript{1} \quad Yuqian Zhang\textsuperscript{2}\\[0pt]
Yang Lu\textsuperscript{2} \quad Chaoyu Feng\textsuperscript{2} \quad Dongqing Zou\textsuperscript{2} \quad Yulun Zhang\textsuperscript{1,}\thanks{Corresponding author: Yulun Zhang, \href{mailto:yulun100@gmail.com}{\texttt{yulun100@gmail.com}}.}\\[2pt]
\textsuperscript{1}Shanghai Jiao Tong University \qquad \textsuperscript{2}Xiaomi Corporation
}

\begin{document}
\maketitle

\begin{abstract}
Local motion blur suppresses fine textures and weakens object boundaries. To reconstruct missing details, pretrained generative models offer rich priors, but full-image multi-step inference is computationally expensive at high resolutions. We therefore propose LoCoFlow, a one-step generative framework built on a pretrained flow model for high-resolution local motion deblurring (LMD). It obtains blur localization and contextual representations through a shallow restoration prefix applied to the full image. The model uses localization results to concentrate generative computation on blurry regions. To retrieve full-image context for detail reconstruction, we design a global context aggregator (GCA) that uses local visual queries and predefined text queries. Moreover, assessing residual blur remains challenging, as general-purpose image quality metrics lack explicit sensitivity to blur. We propose deep edge probability divergence (DEPD), a blur-sensitive metric that assesses edge consistency through the Kullback--Leibler (KL) divergence between deep edge probabilities of sharp and restored images. Experiments show that LoCoFlow outperforms state-of-the-art (SOTA) methods in image quality metrics and visual quality on real-world LMD datasets and supports high-resolution restoration. DEPD is sensitive to blur severity and agrees well with human judgments.
\end{abstract}

\vspace{-6mm}
\section{Introduction}
\label{sec:intro}
\vspace{-1mm}
Local motion deblurring (LMD) aims to restore images captured by a relatively stable camera when objects move rapidly during exposure. These images typically contain a sharp background and moving objects with blurred edges and textures. Modern stabilization hardware and algorithms reduce blur caused by camera shake. However, local blur caused by object motion remains common. In everyday photography, automatic exposure does not always provide a shutter speed fast enough to freeze motion. The resulting blur is particularly pronounced in high-resolution images, where it obscures fine textures and weakens object boundaries. Effective LMD therefore requires restoring blurred objects while preserving fine details in sharp regions.

\begin{figure}[t]
    \centering
    \setlength{\tabcolsep}{0pt}{\scriptsize
    \begin{tabular}{@{}c@{\hspace{1pt}}c@{\hspace{1pt}}c@{}}
        \includegraphics[width=0.327\linewidth]{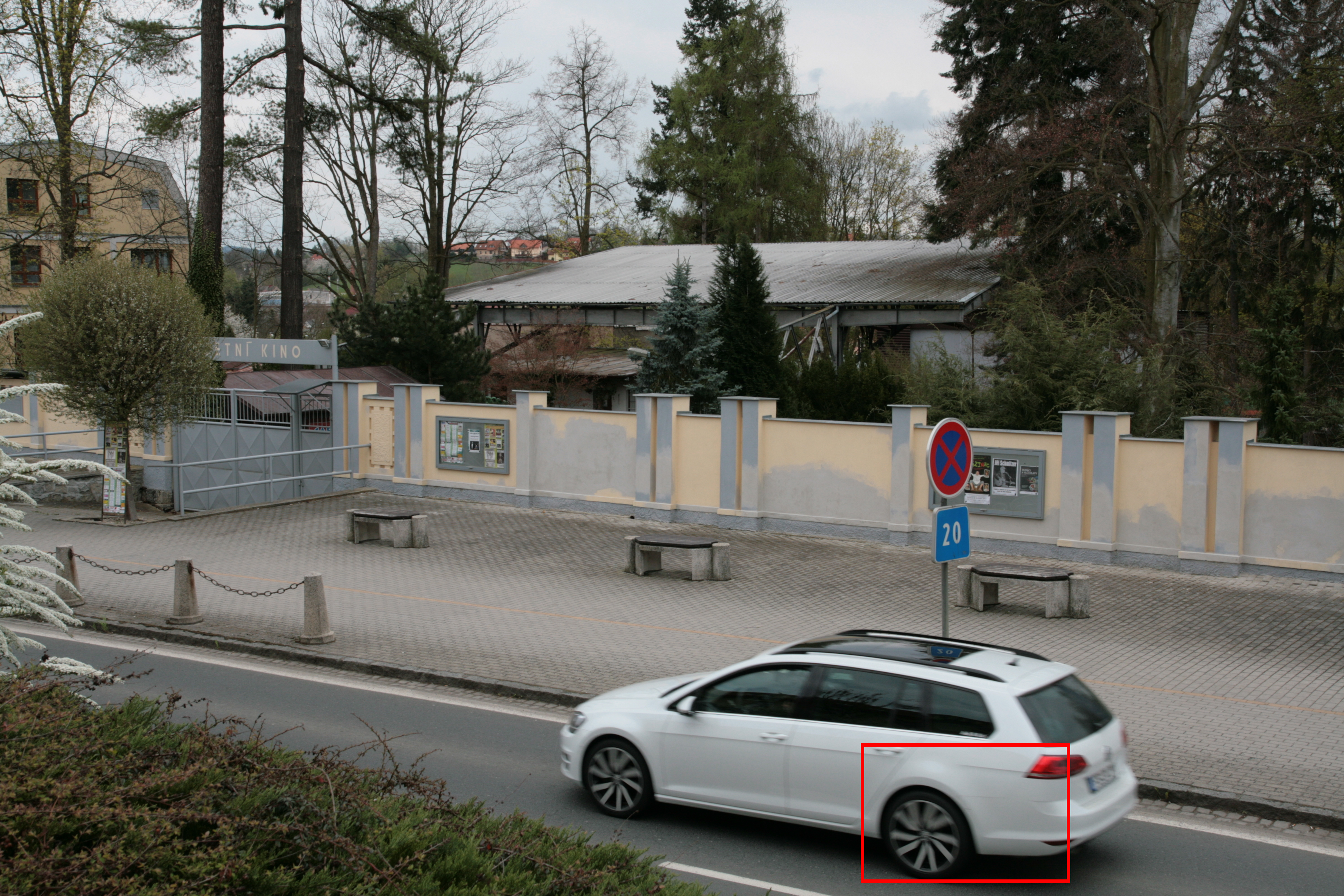} &
        \includegraphics[width=0.327\linewidth]{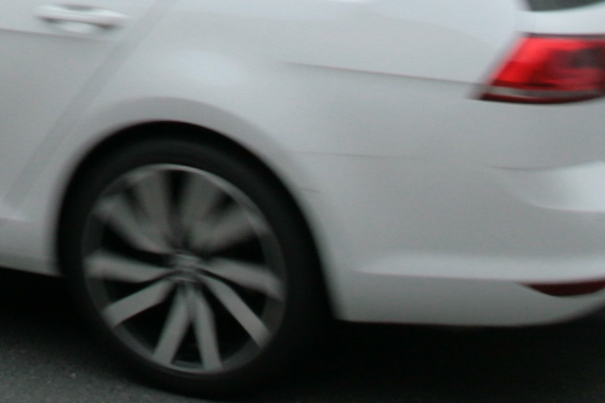} &
        \includegraphics[width=0.327\linewidth]{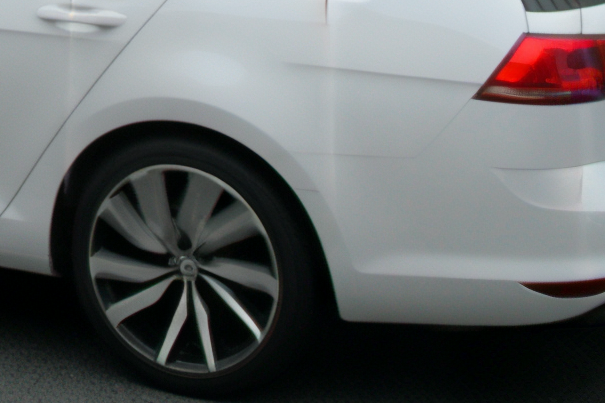} \\[0pt]
        Full input (3,888$\times$2,592) & Blur / Runtime & DeblurDiff / over 1 min  \\[2pt]
        \includegraphics[width=0.327\linewidth]{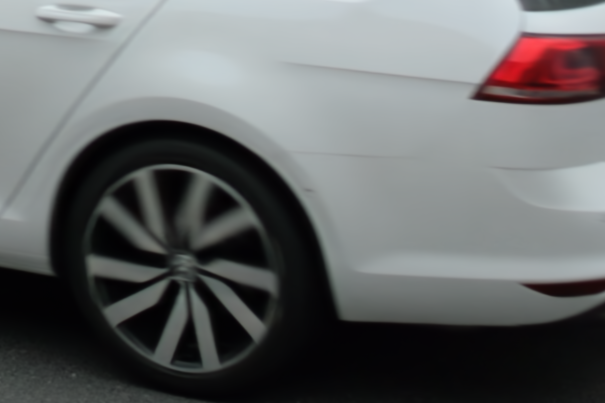} &
        \includegraphics[width=0.327\linewidth]{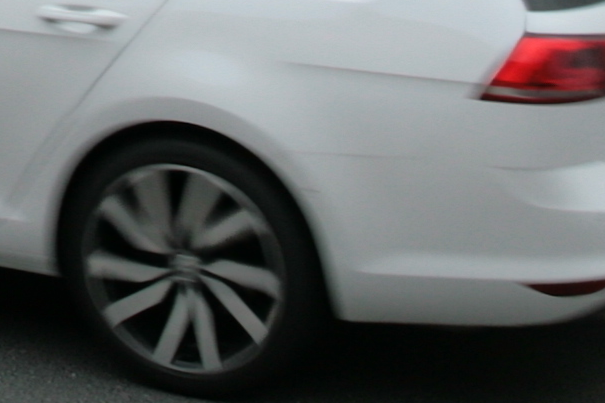} &
        \includegraphics[width=0.327\linewidth]{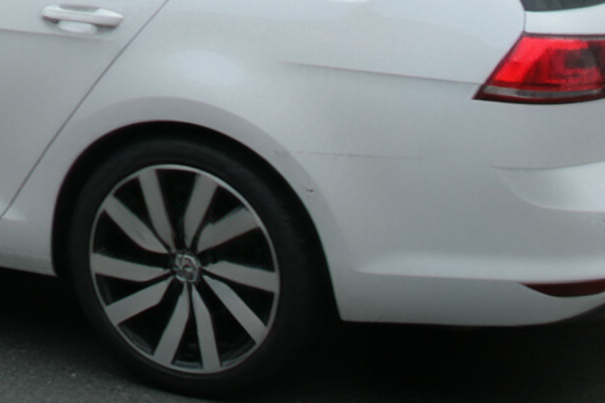} \\[0pt]
        M2AENet / 6.42 s & Restormer / 10.62 s & LoCoFlow / 5.66 s 
    \end{tabular}}\vspace{-2mm}
    \caption{Qualitative comparison on a real-world image. Runtime is measured on a single NVIDIA RTX A6000 GPU.}\vspace{-6mm}
    \label{fig:real-world-car-selected-2}
\end{figure}

Existing LMD methods~\cite{zamir2022restormer,cho2021MIMOUnet,kupyn2019deblurganv2,shang2025m2aenet} often train task-specific models from scratch. They learn restoration mappings from paired blurred and sharp images. LBAG~\cite{li2023reloblur} uses blur-aware gating to target blurred regions. LMD-ViT~\cite{li2024lmdvit} uses adaptive window pruning to concentrate computation on regions requiring restoration. These methods improve local blur removal while preserving sharp regions. Surrounding context provides structural and texture cues for reconstruction. However, severe motion blur removes substantial high-frequency information. Different sharp textures can produce similar blurry observations. Restoration mappings learned from limited paired data struggle to recover details, often producing overly smooth textures.

Diffusion-based generative methods~\cite{Rombach2022LDM,sd21,flux-2-2025} offer an approach to reconstructing missing details. Through large-scale image pretraining, these models learn rich natural image priors that guide texture generation in blurred regions. Existing studies~\cite{kong2025deblurdiff,liu2025fidediff,gong2025haodiff} apply diffusion models to global deblurring and demonstrate their potential to improve perceptual quality. Among these approaches, one-step diffusion reduces sampling latency while balancing restoration quality and efficiency. However, pretrained diffusion models typically have large parameter counts. Full-image inference at high resolutions remains computationally expensive. As illustrated in Fig.~\ref{fig:real-world-car-selected-2}, DeblurDiff requires minutes of time to process this high-resolution photograph. For LMD, full-image processing also spends substantial computation on regions that are already sharp. Efficiently applying pretrained generative priors to locally blurred regions thus remains a key challenge in high-resolution LMD.

Beyond efficient restoration, accurately assessing LMD is another key challenge. Pixel-based metrics such as PSNR and SSIM~\cite{wang2004ssim} measure the differences between sharp and restored images. However, existing studies~\cite{yu2024supir,gong2025haodiff,kong2025deblurdiff,whang2022deblurring} show that smooth restoration results can receive favorable fidelity scores while remaining visibly blurry. Perceptual metrics such as LPIPS~\cite{zhang2018lpips} and DISTS~\cite{ding2020dists} use deep features to capture perceptual differences between images. However, these metrics do not specifically target motion blur. Their aggregate scores do not directly explain residual blur or edge recovery. For LMD, explicit edge representations can assess edge-structure recovery and offer a targeted, interpretable complement to fidelity and perceptual metrics.

\begin{figure}[t]
    \centering
    \includegraphics[width=\linewidth]{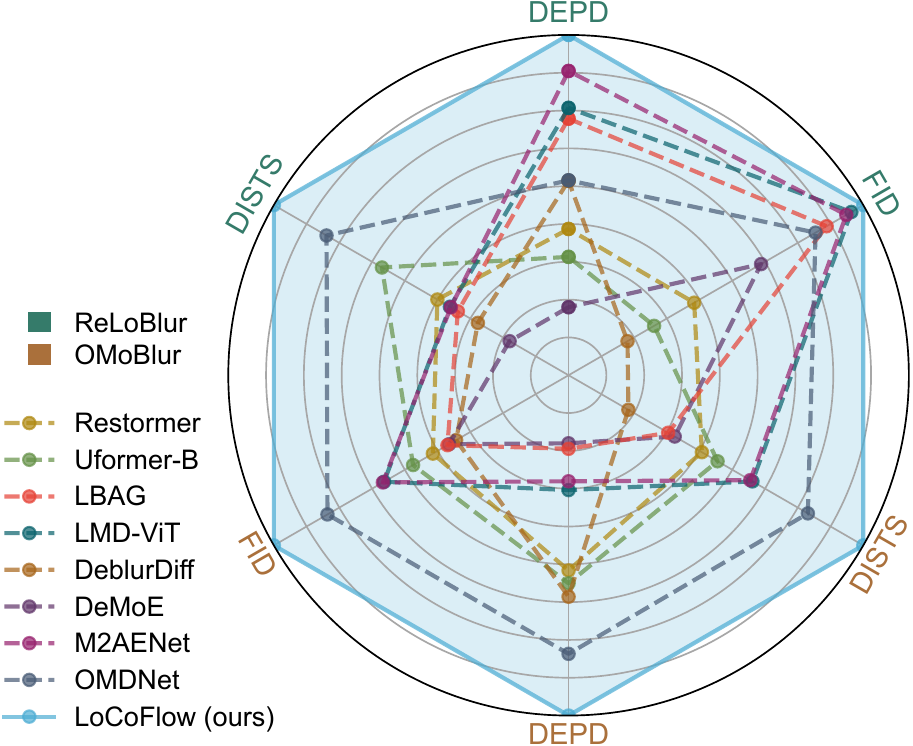} \vspace{-2mm}
    \caption{Quantitative comparisons on ReLoBlur and OMoBlur. Lower-is-better metrics are inverted for directional consistency.}\vspace{-5mm}
    \label{fig:radar_comparison}
\end{figure}

High-quality local restoration benefits from full-image context, while efficient inference requires accurate blur localization. Notably, intermediate restoration features retain image content and respond to blurry regions, enabling joint context extraction and blur localization. Building on this insight, we propose LoCoFlow, a one-step generative restoration framework based on a pretrained flow model for high-resolution LMD, with its quantitative performance summarized in Fig.~\ref{fig:radar_comparison}. \textbf{Firstly}, we attach a segmentation head to a selected early layer and jointly train restoration and localization. The resulting shallow restoration prefix provides blur masks and full-image features. \textbf{Secondly}, we use these masks to concentrate generative computation on selected regions. We design a global context aggregator (GCA) that retrieves full-image information through local visual queries and predefined text queries to condition local restoration. Decoupling mask prediction from restoration further enables customized masks for region-controllable LMD. \textbf{In addition}, we introduce deep edge probability divergence (DEPD) to assess edge-structure consistency. It computes pixel-wise KL divergence between edge probability distributions from sharp and restored images, providing a targeted and interpretable evaluation for LMD.

Our contributions can be summarized as follows.
\begin{itemize}
    \item We propose LoCoFlow, a one-step generative framework based on a pretrained flow model for high-resolution LMD. It reconstructs missing details while concentrating generative computation on locally blurry regions.
    \item We exploit early restoration features to jointly obtain blur masks and full-image context, followed by context aggregation with GCA through visual and text queries. Decoupled mask prediction enables region-controllable LMD.
    \item We introduce DEPD, a blur-sensitive metric based on the KL divergence between deep edge probability distributions. It provides a targeted and interpretable assessment of edge-structure recovery against sharp references.
    \item Experiments show that LoCoFlow outperforms SOTA methods in image quality metrics and visual quality on real-world LMD datasets. DEPD is sensitive to varying blur severity and agrees well with human judgments.
\end{itemize}

\section{Related work}
\label{sec:Related}

\subsection{Single-image deblurring}

Image deblurring research spans traditional methods based on explicit blur kernel estimation and deconvolution and deep networks that learn to map blurry images to sharp images. Deep deblurring methods emphasize multiscale representations and information exchange across scales, which guide the design of restoration architectures such as DeepDeblur~\cite{nah2017deep}, SRN~\cite{tao2018scale}, and MIMO-UNet~\cite{cho2021MIMOUnet}.

HINet~\cite{chen2021hinet} employs a two-stage restoration architecture and introduces half instance normalization modules in the encoder.
These modules normalize half of the channels while leaving the remainder unnormalized. Restormer~\cite{zamir2022restormer} computes attention across channels and uses depthwise convolutions in its feed-forward network to capture local spatial information. Uformer~\cite{wang2022uformer} computes attention within windows using locally enhanced transformer blocks to reduce computational cost. Its hierarchical multiscale architecture broadens information exchange, while depthwise convolutions capture additional local spatial information.

DeblurGAN-v2~\cite{kupyn2019deblurganv2} incorporates a feature pyramid into its generator and employs a relativistic discriminator at two scales for adversarial training. DeMoE~\cite{feijoo2026demoe} uses a mixture-of-experts framework built on NAFNet. It selects experts based on input blur characteristics, enabling a single model to handle diverse blur conditions. To address localized blur caused by object motion, Yu et al. introduce the OMoBlur dataset and propose OMDNet~\cite{yu2026omoblur}, which extracts motion and appearance features separately. During training, OMDNet uses sharp frames from the beginning and end of the exposure interval to construct optical-flow-based supervision that guides the restoration of locally blurred regions.

\begin{figure}[t]
    \centering
    \captionsetup[subfigure]{font=footnotesize,position=top,justification=raggedright,singlelinecheck=false,skip=1pt}
    \begin{subfigure}{\columnwidth}
        \centering
        \resizebox{\linewidth}{!}{\begin{tikzpicture}[every node/.style={inner sep=0pt,outer sep=0pt}]
                \node[anchor=north west] (c1) at (0,0) {\shortstack{\includegraphics[width=.19\columnwidth]{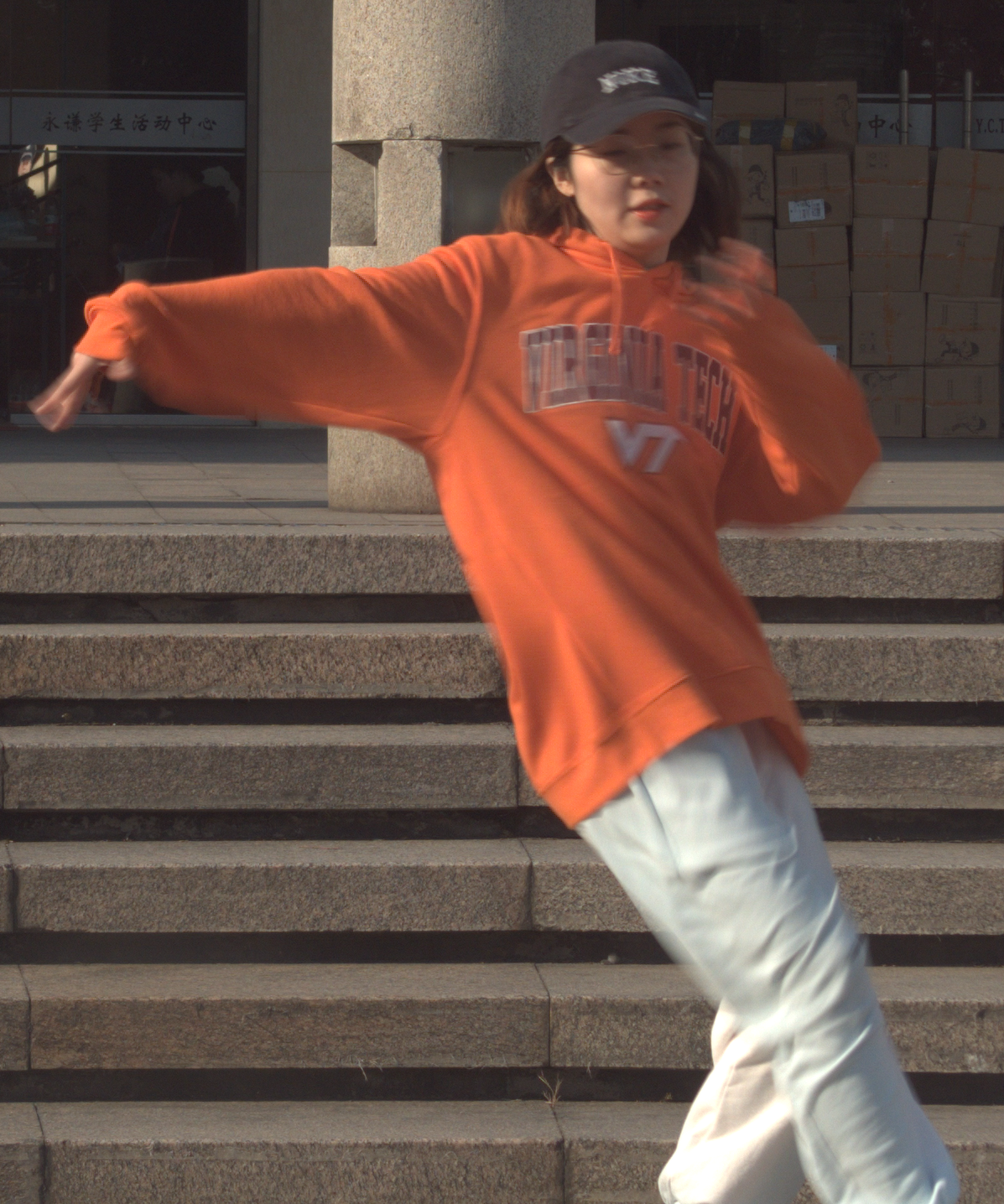}\\[-1.5pt]\includegraphics[width=.19\columnwidth]{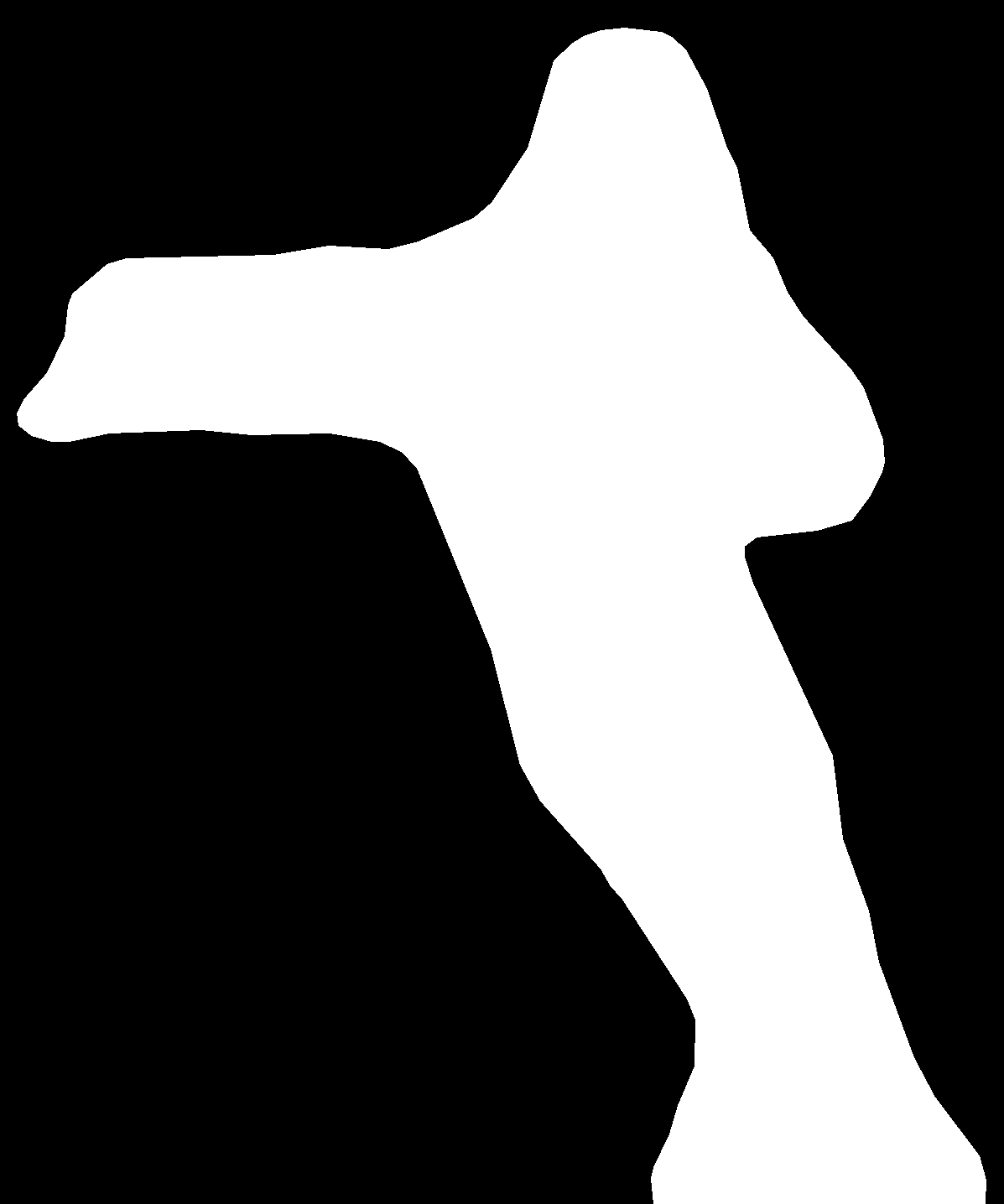}}};
                \node[anchor=north west] (c2) at ([xshift=1.4pt]c1.north east) {\shortstack{\includegraphics[width=.19\columnwidth]{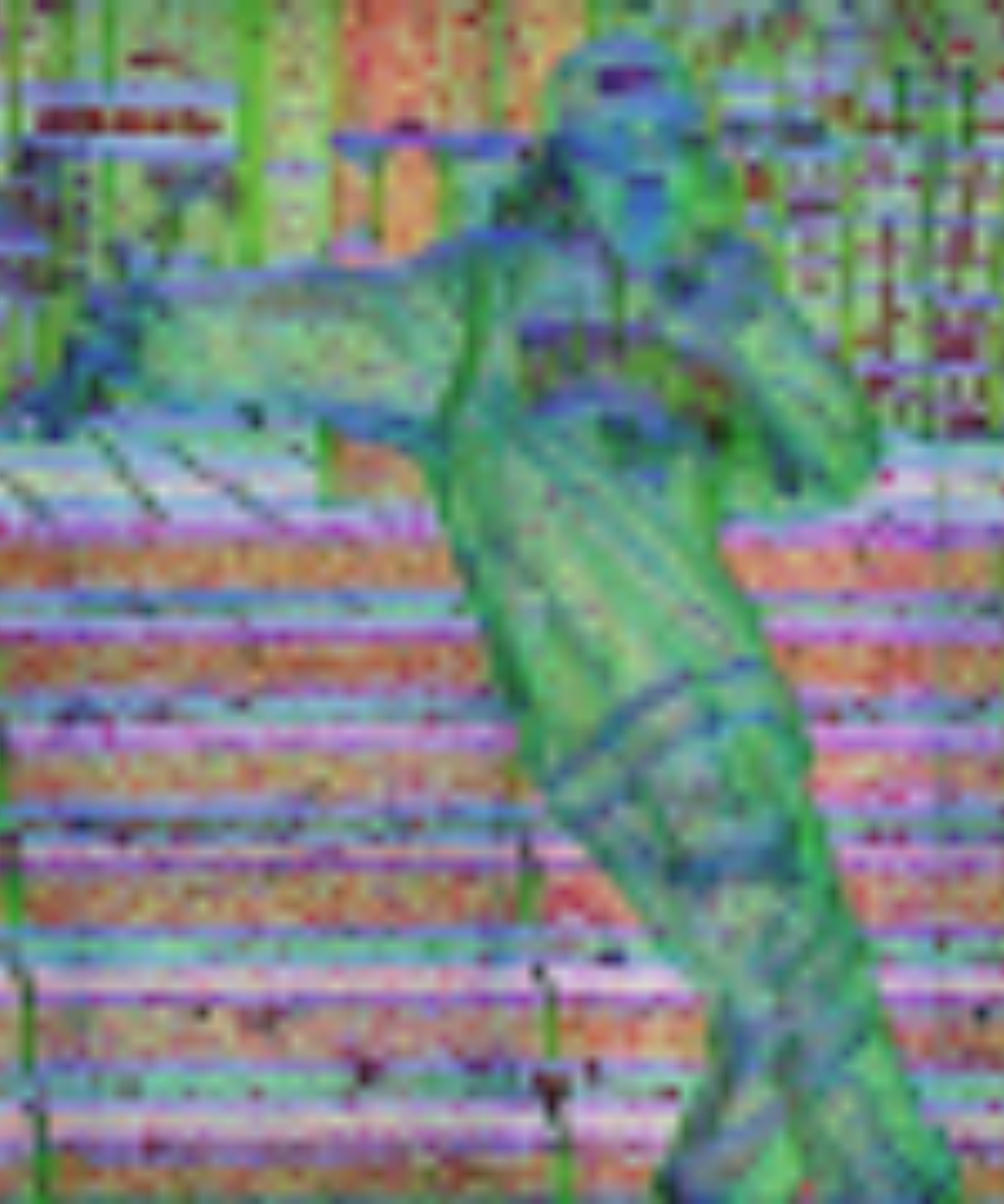}\\[-1.5pt]\includegraphics[width=.19\columnwidth]{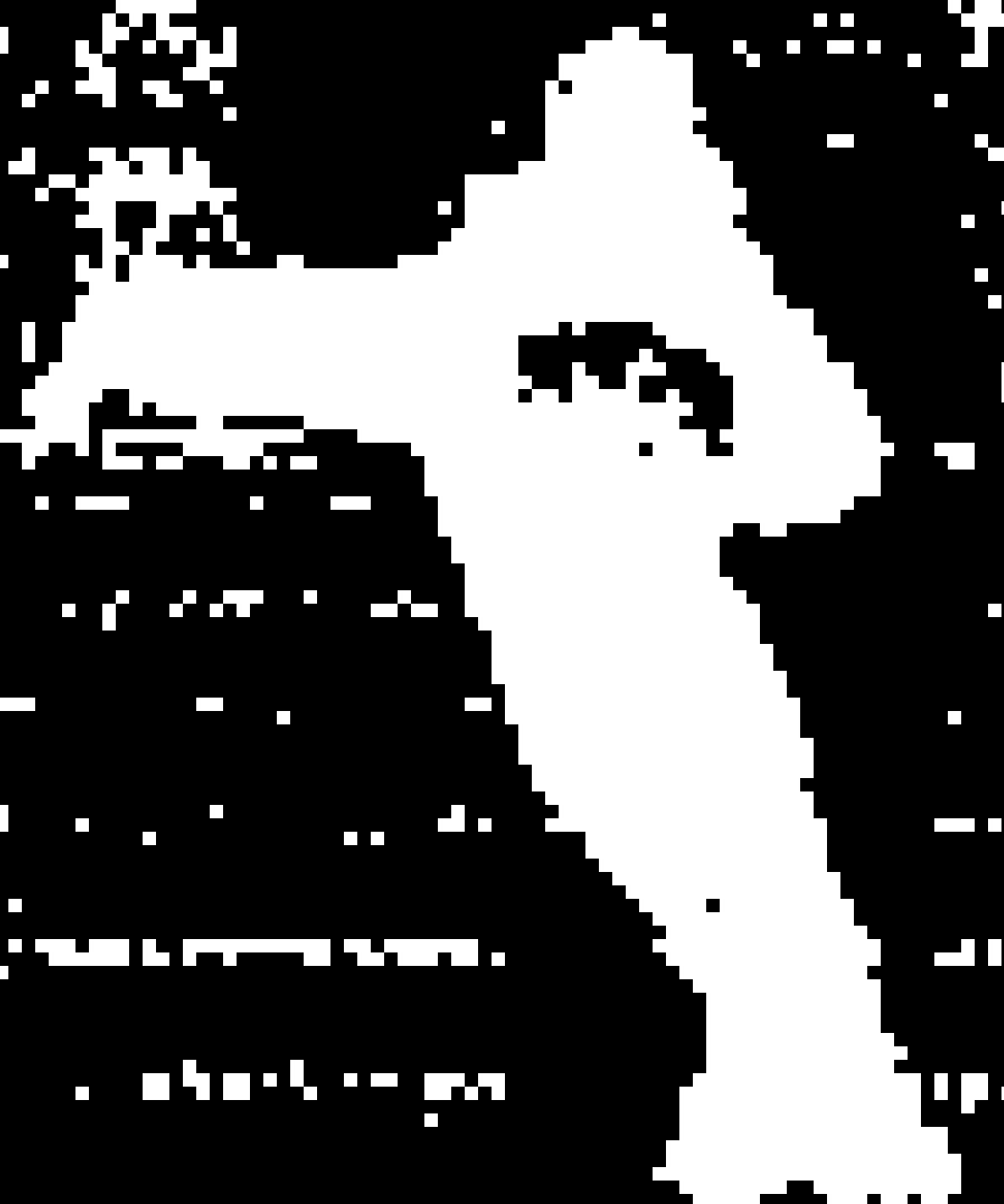}}};
                \node[anchor=north west] (c3) at ([xshift=1.4pt]c2.north east) {\shortstack{\includegraphics[width=.19\columnwidth]{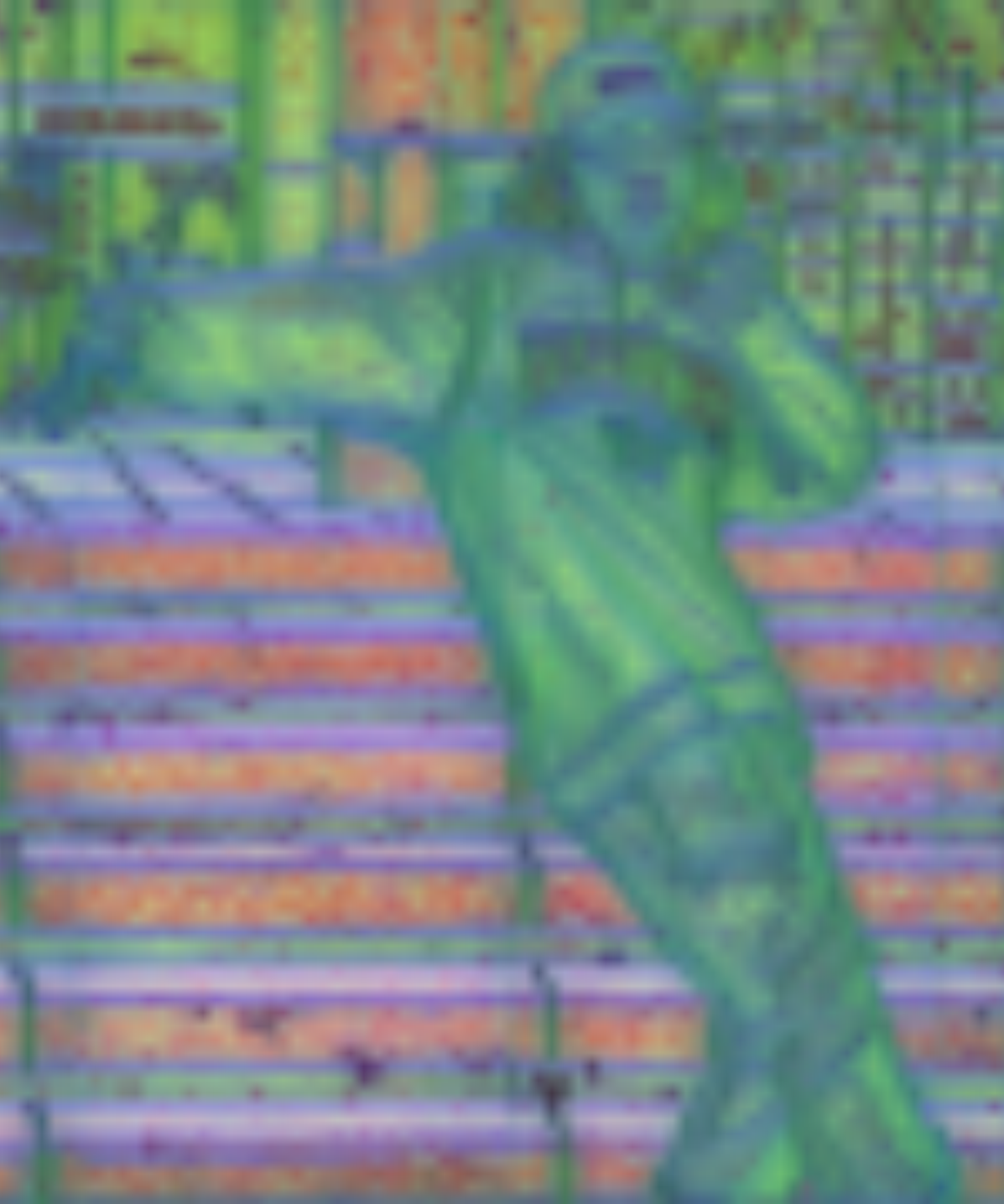}\\[-1.5pt]\includegraphics[width=.19\columnwidth]{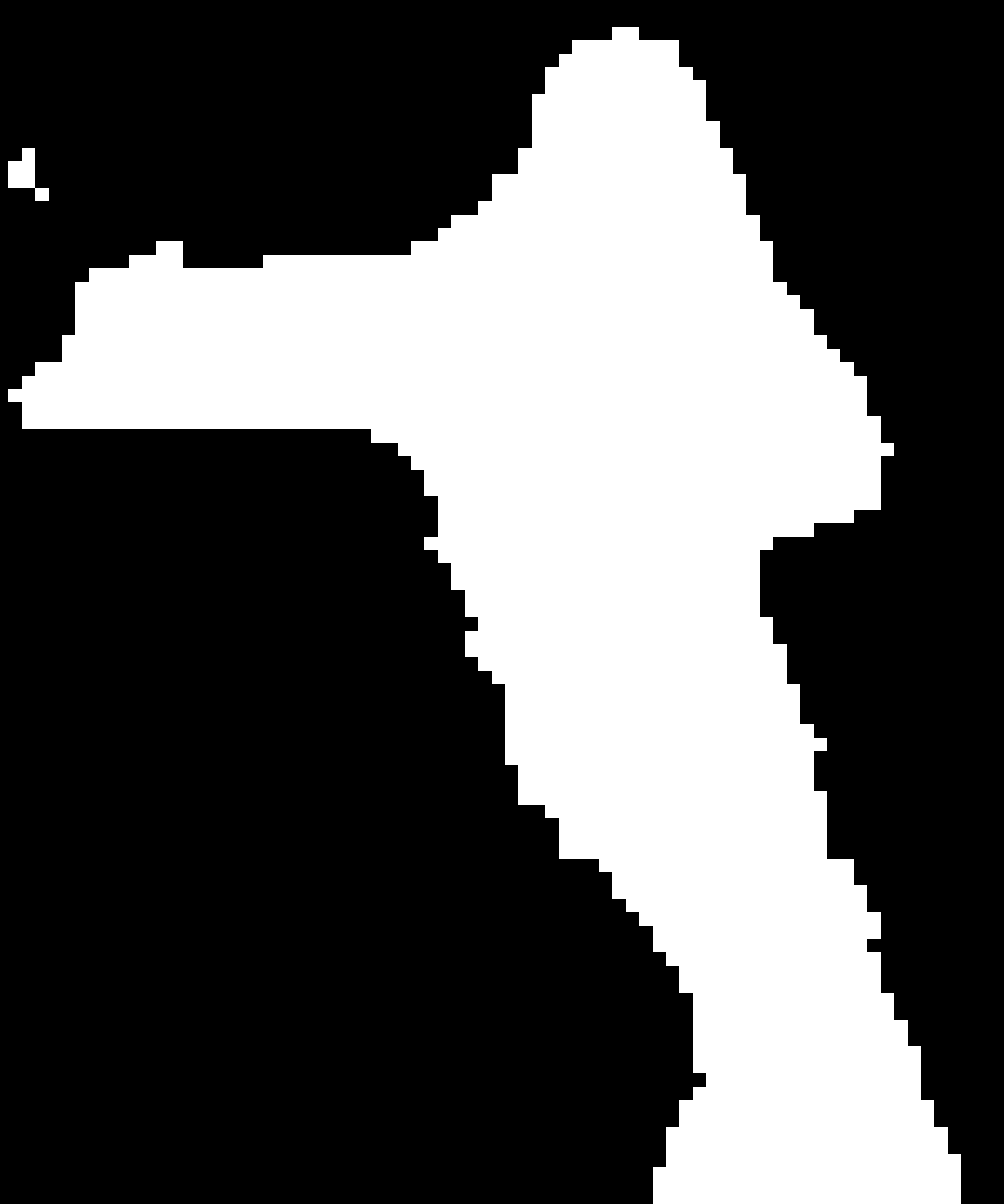}}};
                \node[anchor=north west] (c4) at ([xshift=1.4pt]c3.north east) {\shortstack{\includegraphics[width=.19\columnwidth]{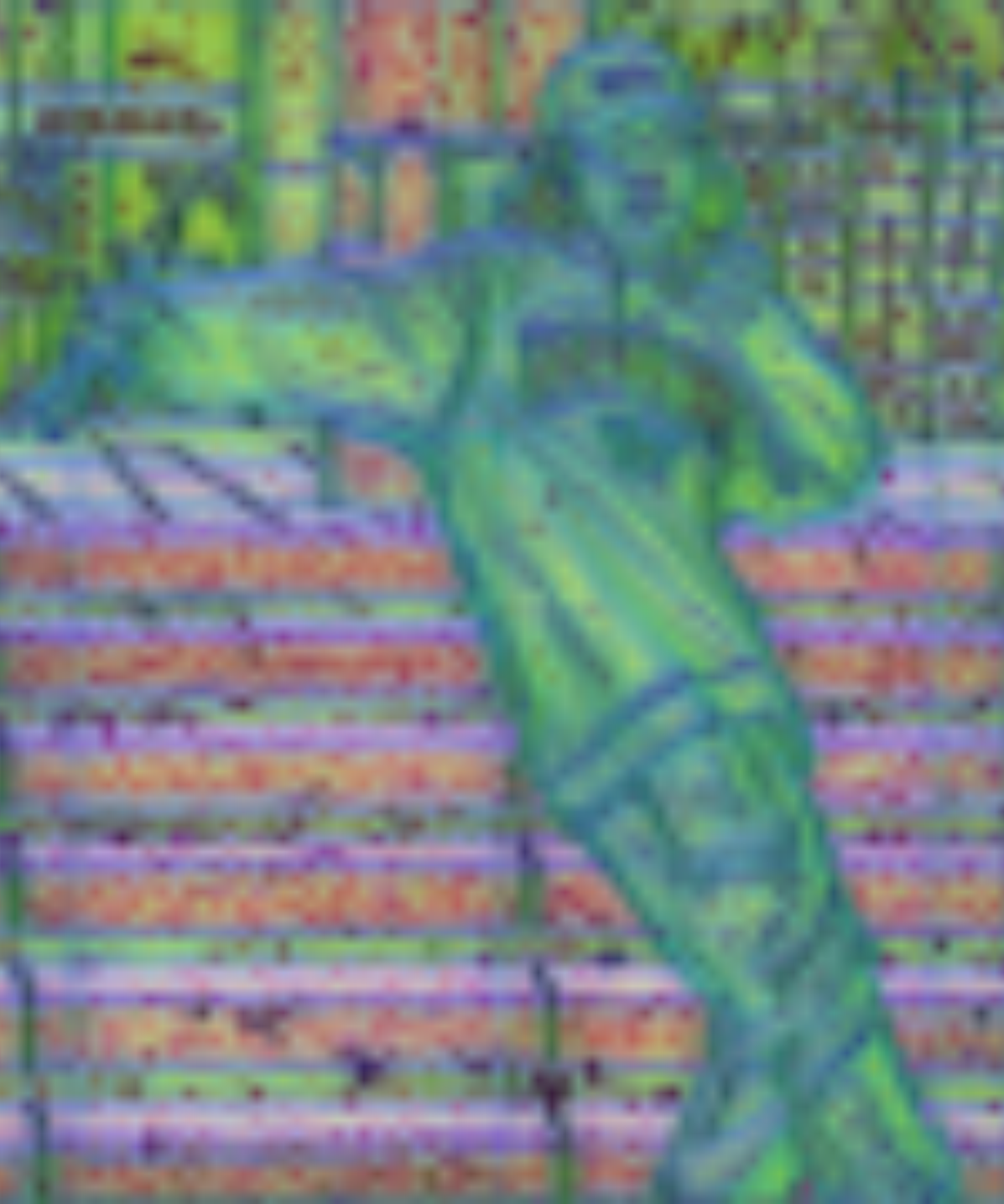}\\[-1.5pt]\includegraphics[width=.19\columnwidth]{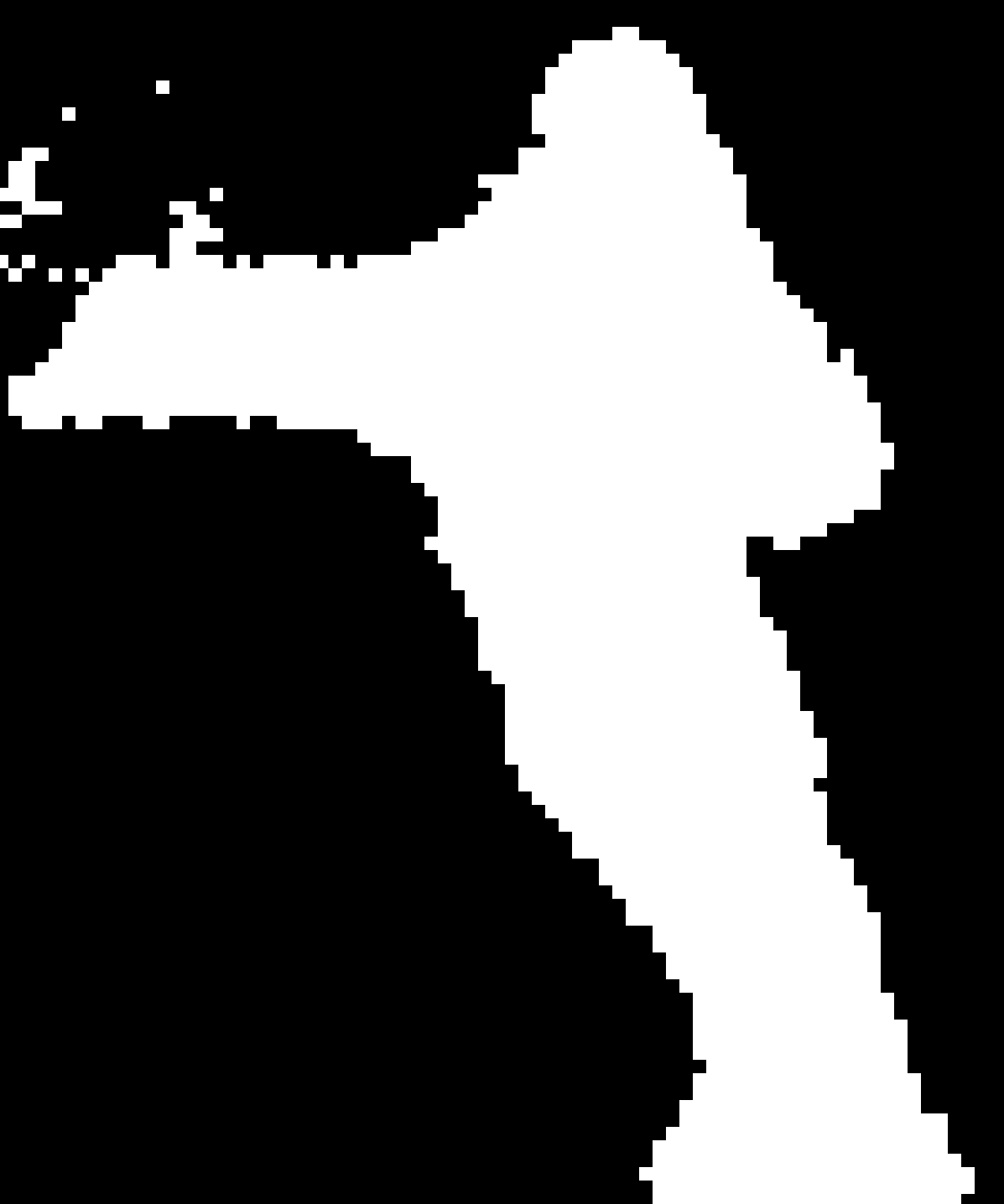}}};
                \node[anchor=north west] (c5) at ([xshift=2pt]c4.north east) {\shortstack{\includegraphics[width=.19\columnwidth]{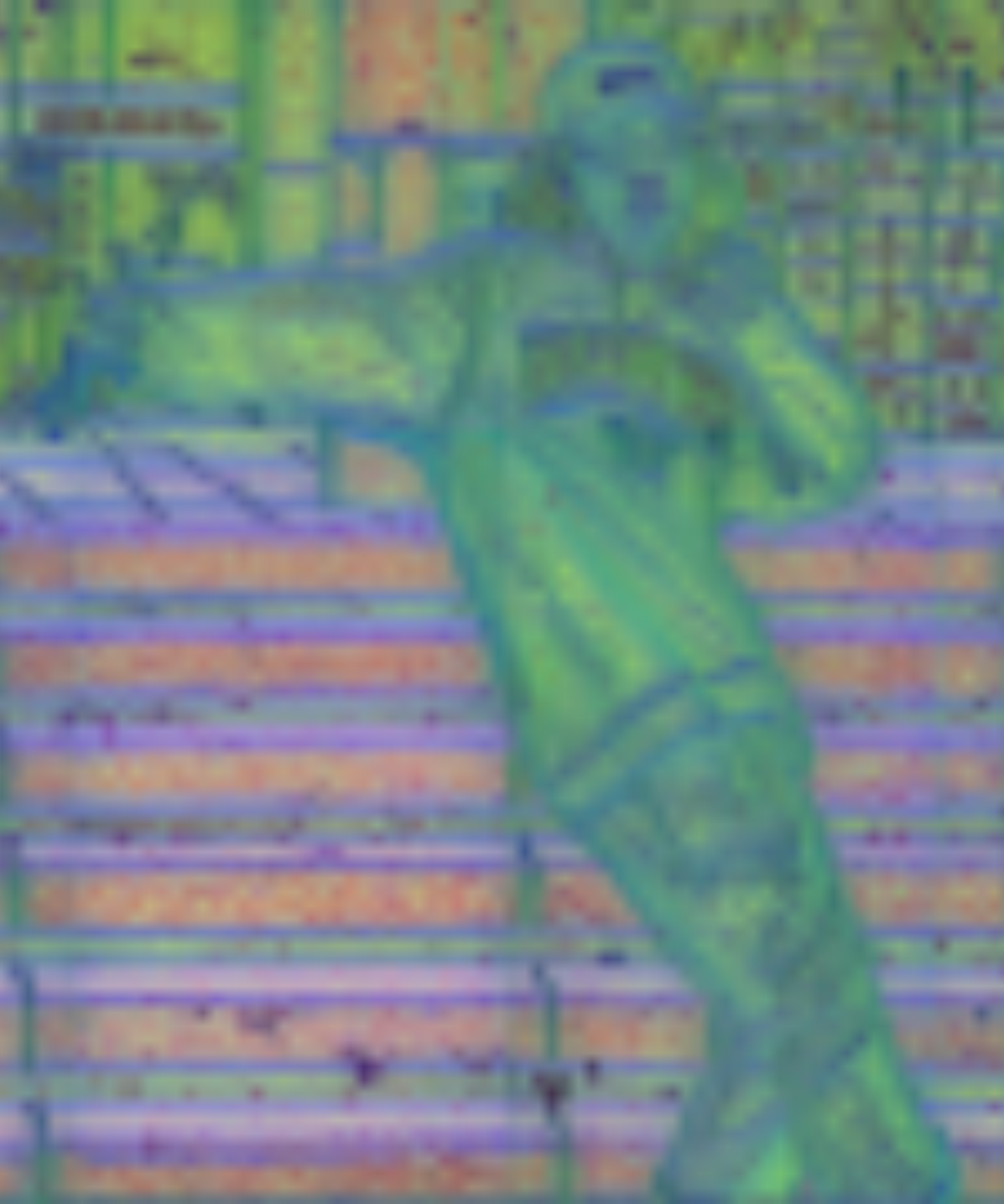}\\[-1.5pt]\includegraphics[width=.19\columnwidth]{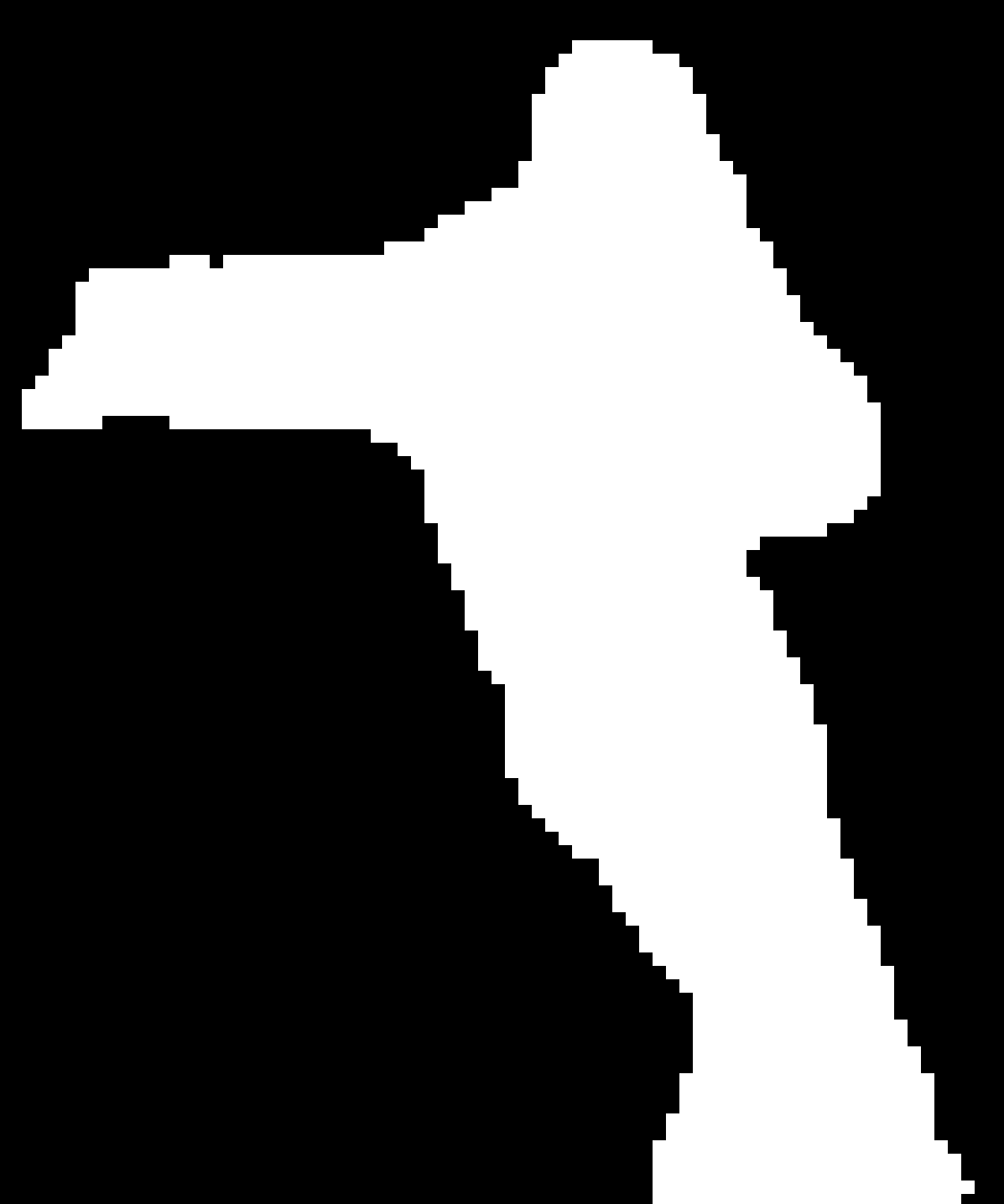}}};
                \definecolor{locoframe}{HTML}{9CEC7D}
                \draw[locoframe,line width=1.2pt] (c3.north west) rectangle (c3.south east);
                \draw[dash pattern=on 2pt off 1.5pt,line width=0.4pt] ([xshift=1pt,yshift=1pt]c4.north east) -- ([xshift=1pt,yshift=-8pt]c4.south east);
\node[anchor=north,yshift=-4pt,font=\scriptsize] at (c1.south) {Input / GT};
\node[anchor=north,yshift=-4pt,font=\scriptsize] at (c2.south) {VAE latent};
\node[anchor=north,yshift=-4pt,font=\scriptsize] at (c3.south) {Rest. block 2};
\node[anchor=north,yshift=-4pt,font=\scriptsize] at (c4.south) {Rest. block 5};
\node[anchor=north,yshift=-4pt,font=\scriptsize] at (c5.south) {Stage 1 block 2};
            \end{tikzpicture}} \vspace{-6mm}
        \caption{Feature and mask visualization.}
        \label{fig:layer_analysis_visual}
    \end{subfigure}
    \begin{subfigure}{\columnwidth}
        \centering
        \includegraphics[width=\linewidth]{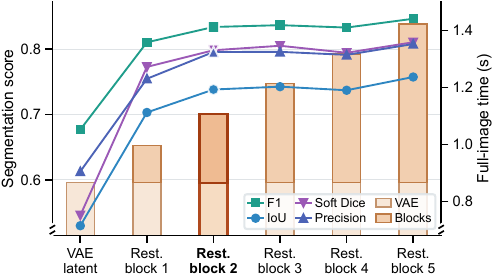}\vspace{-1mm}
        \caption{Localization quality and runtime.} \vspace{-1mm}
        \label{fig:layer_analysis_depth}
    \end{subfigure}\vspace{-2mm}
    \caption{Feature visualization and blur localization across depths. Rest.\ denotes the restoration-only model. Stage 1 jointly learns restoration and localization. (a) PCA projections and predicted masks for a ReLoBlur test image. (b) Linear-probe results on validation images held out from the training split and blur-localization latency on a 2,152$\times$1,436 image using an RTX A6000.}
    \label{fig:layer_analysis} \vspace{-4mm}
\end{figure}

\subsection{Pretrained models for restoration}

In ill-posed image restoration tasks, priors learned solely from limited task-specific training data may be insufficient to address diverse real-world degradations. Large-scale pretrained models~\cite{Rombach2022LDM,podell2023sdxl} are therefore increasingly incorporated into restoration frameworks~\cite{wu2024seesr,yu2024supir,wang2024osdface,gong2025haodiff,gong2026lightup} to provide richer structural and semantic priors. These priors complement task-specific supervision and guide reconstruction when degraded observations provide insufficient information about the image structures and textures.

SUPIR~\cite{yu2024supir} uses the pretrained SDXL model to guide photo-realistic image restoration, leveraging its generative priors to reconstruct plausible structures and textures from degraded inputs. DA-CLIP~\cite{luo2023controlling} adapts CLIP~\cite{radford2021lclip} for image restoration using an additional image controller. It guides the frozen CLIP image encoder to extract content representations from degraded images and predicts degradation representations. These representations guide restoration through cross-attention and prompt learning, respectively. For motion deblurring, DeblurDiff~\cite{kong2025deblurdiff} predicts spatially varying convolution kernels in latent space. Adaptive convolution with these predicted kernels provides structural guidance for restoration with a pretrained diffusion model.

\section{Method}
Local motion deblurring (LMD) requires accurate blur localization and full-image guidance for detail reconstruction. Notably, intermediate restoration features can serve both purposes, providing blur-localization signals while retaining image content. Building on this dual role, we propose LoCoFlow, a one-step local generative restoration framework with a two-stage training scheme. In the first stage, we analyze intermediate features to select the segmentation head position and introduce segmentation supervision alongside restoration training (Sec.~\ref{sec:stage1}). In the second stage, we freeze the preceding network. Its predicted mask selects local processing regions, while its intermediate features provide global context for generative restoration (Sec.~\ref{sec:stage2}). This design concentrates the main restoration computation on blurry regions while retaining structural cues beyond them. Finally, we introduce DEPD, a metric based on deep edge probability responses, to assess edge recovery in local deblurring (Sec.~\ref{sec:iqa}).

\subsection{Blur localization during restoration}
\label{sec:stage1}
\paragraph{Localization analysis.} Existing LMD methods~\cite{li2024lmdvit,li2023reloblur,shang2025m2aenet,yu2026omoblur} often predict blur masks at multiple scales or depths to guide gating and computation allocation. For computationally expensive generative restoration, we prioritize early-layer localization to select processing regions before main computation. A direct approach attaches a segmentation head at each candidate layer and trains joint models to compare blur-localization performance. However, segmentation supervision enhances blur awareness at the selected layer, obscuring where the restoration backbone naturally encodes regional differences. Previous studies~\cite{baranchuk2022label,helbling2025conceptattention} show that intermediate features in pretrained generative models contain structural and semantic information for segmentation. Meanwhile, LMD requires reconstructing blurry regions while preserving sharp content, which may provide implicit region-learning signals. We therefore probe features at different depths of a restoration model trained without localization supervision to assess blur-localization cues.

We first fine-tune the pretrained FLUX.2~\cite{flux-2-2025} using MSE and DISTS~\cite{ding2020dists} losses without localization supervision. We then freeze the restoration backbone and train linear segmentation probes on image features from different dual-stream blocks. We apply the same analysis to latents from the variational autoencoder (VAE)~\cite{kingma2014vae} encoder. As shown in Fig.~\ref{fig:layer_analysis}(a), the early restoration features already contain effective localization signals. Their localization performance on validation images substantially exceeds that of VAE latents. Further depth analysis shows that the second block captures substantial early localization gains. Deeper layers offer additional gains but require more full-image computation, as shown in Fig.~\ref{fig:layer_analysis}(b). We therefore select the second dual-stream block to guide local generation.

\begin{figure*}[t]
    \centering
    \includegraphics[width=0.85\textwidth]{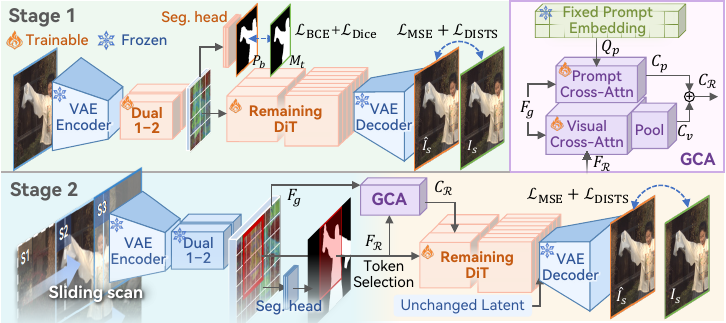} \vspace{-3mm}
    \caption{Overview of LoCoFlow. Stage~1 jointly trains restoration and blur localization, with a segmentation head after the second dual-stream block. In Stage~2, the frozen shallow prefix provides blur masks and full-image features. GCA aggregates context through local visual queries and fixed text queries to guide one-step local restoration. Both stages fine-tune the generative backbone through LoRA.}\vspace{-3mm}
    \label{fig:framework}
\end{figure*}

\paragraph{Stage 1 training.} Accordingly, we jointly train restoration and localization in the first stage, as shown in Fig.~\ref{fig:framework}. We use FLUX.2 as the generative backbone. Given a blurry image $I_b$, the frozen VAE encoder $\mathcal{E}$ extracts a latent representation. We rearrange and normalize it into image tokens, denoted as $z_b=\mathcal{P}(\mathcal{E}(I_b))$. The generative backbone $v_\theta$ takes $z_b$, a fixed timestep $t_\ast$, and a text condition $c$ as inputs. We extract image features $F_2$ from the second dual-stream block. A lightweight segmentation head predicts token-level blur probabilities as $P_b=\sigma(H_{\mathrm{seg}}(F_2))$, where $\sigma$ denotes the sigmoid function. The head uses a $1\times1$ projection and two $3\times3$ convolutions, followed by a single-channel output layer. Meanwhile, the backbone continues processing the image features and predicts a vector field. Following the settings of prior work~\cite{wang2026strsr}, we obtain the restored representation through a single update:
\begin{equation}
    \hat z_s=z_b-\Delta t\,v_\theta(z_b,t_\ast,c),
    \label{eq:one_step_restoration}
\end{equation}
where $t_\ast=\Delta t=0.8$. We then reverse the normalization and rearrangement and decode the result using the frozen VAE decoder $\mathcal{D}$, yielding $\hat I_s=\mathcal{D}(\mathcal{P}^{-1}(\hat z_s))$. Blur prediction serves as an auxiliary output.

We jointly optimize restoration and blur localization. The restoration objective combines MSE and DISTS~\cite{ding2020dists} losses. The localization objective combines binary cross-entropy (BCE) and Dice~\cite{milletari2016vnet} losses to supervise token-level blur probabilities and regional overlap, respectively. We construct the soft target $M_t$ by averaging ground-truth mask values within each token region. This preserves partial coverage at blur boundaries. The first-stage objective is:
\begin{equation}
\begin{aligned}
    \mathcal{L}_{\mathrm{s1}}
    ={}&\mathcal{L}_{\mathrm{MSE}}(\hat I_s,I_s)
    +\mathcal{L}_{\mathrm{DISTS}}(\hat I_s,I_s)\\
    &+\lambda_{\mathrm{seg}}\bigl[
    \mathcal{L}_{\mathrm{BCE}}(P_b,M_t)
    +\mathcal{L}_{\mathrm{Dice}}(P_b,M_t)
    \bigr],
\end{aligned}
\label{eq:stage1_loss}
\end{equation}
where $I_s$ is the sharp reference image and $\lambda_{\mathrm{seg}}=0.1$.

\subsection{Globally guided local generative restoration}
\label{sec:stage2}

After first-stage training, predicted masks define local processing regions, while intermediate features provide full-image context. Processing only local tokens restricts access to surrounding structural and texture cues. When blurry objects span multiple windows, incomplete object structures can impair detail reconstruction and restoration consistency. We therefore use full-image context to guide spatially consistent local generative restoration across windows.

During second-stage training, we freeze the VAE, the first two dual-stream blocks, and the segmentation head from the first stage. We collect image features from the second dual-stream block across the full image to construct a feature bank $F_g$. The segmentation head produces a blur probability map $P_g$. For each training crop, we extract the corresponding blur probabilities and uniformly sample a threshold from $[0,0.5]$ to construct a mask $\hat M_t$. With $10\%$ probability, we instead set $\hat M_t$ to an all-one mask covering the entire training crop. We expand the bounding box of each connected component in $\hat M_t$ by 32 pixels to include the boundary neighborhoods between blurry and sharp regions. Their union defines the local processing region $\mathcal R$. We select the corresponding tokens from the training crop's second-block features, yielding $F_{\mathcal R}\in\mathbb R^{N_{\mathcal R}\times d}$, where $N_{\mathcal R}$ is the selected token count and $d$ is the feature dimension.

We design a global context aggregator (GCA) to retrieve full-image information beyond the processing window for local restoration. The visual-query branch queries $F_g$ with local features $F_{\mathcal R}$ and aggregates the retrieved information into a fixed-length condition $C_v$. To exploit the pretrained model's associations between prompt embeddings and generated content, a text-query branch queries $F_g$ with $Q_p$, projected from fixed prompt embeddings, to produce a complementary condition $C_p$. Local queries and global keys use rotary position embeddings based on their original image coordinates to preserve spatial relationships. We add the branch outputs to obtain the fused condition:
\begin{equation}
\begin{aligned}
C_{\mathcal R}=C_v+C_p
={}&\mathcal T\!\left(
\mathcal A_v(Q=F_{\mathcal R},K,V=F_g)
\right)\\
&+\mathcal A_p(Q=Q_p,K,V=F_g),
\end{aligned}
\label{eq:global_context_aggregation}
\end{equation}
where $\mathcal A_v$ and $\mathcal A_p$ both comprise multi-head cross-attention and a feed-forward network (FFN). $\mathcal T$ applies mask-aware spatial average pooling followed by an FFN to map pooled features into a visual condition of 512 tokens.

The fused condition $C_{\mathcal R}$ serves as conditioning input to the remaining backbone. It is added to the condition tokens after the fifth dual-stream block. The conditioned backbone predicts the vector field $V_{\mathcal R}$ for local tokens. We scatter predictions to the original grid, with zero updates elsewhere, and apply Eq.~\eqref{eq:one_step_restoration} before VAE decoding. The objective is $\mathcal L_{\mathrm{s2}}=\mathcal L_{\mathrm{MSE}}(\hat I_s,I_s)+\mathcal L_{\mathrm{DISTS}}(\hat I_s,I_s)$, computed crop-wide to encourage local restoration and preserve sharp content.

\subsection{Controllable inference and quality assessment}
\label{sec:iqa}

\paragraph{Region-controllable inference.}
High-resolution images often exceed the input size used for pretraining and require window-based inference. We apply the lightweight full-image scan used during second-stage training. The scan uses only the VAE encoder, the first two DiT~\cite{peebles2023dit} dual-stream blocks, and the segmentation head to obtain full-image features and a blur mask. Decoupling blur prediction from restoration enables explicit control over processing regions. By default, we use the predicted mask. Users can add masks to include desired restoration regions and exclude selected areas for more selective processing.

\begin{figure}[t]
    \centering
    \includegraphics[width=\linewidth]{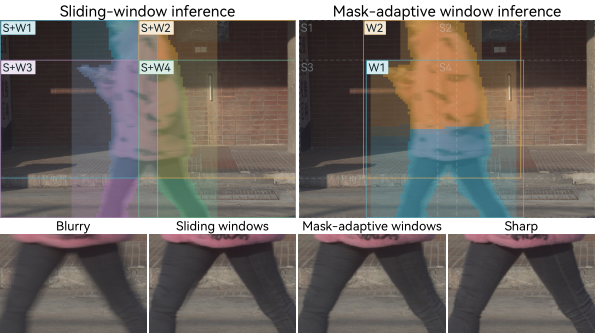} \vspace{-6mm}
\caption{Sliding-window and mask-adaptive inference. We show scan and restoration windows with token routing on a cropped input and compare restored crops from full-image inference.} \vspace{-4mm}
    \label{fig:window_inference}
\end{figure}

We select $1024\times1024$ restoration windows based on the mask. A naive sliding-window approach reuses the scanning windows for restoration. This can split a blurry object across several windows, increasing generation and decoding costs. As shown in Fig.~\ref{fig:window_inference}, mask-adaptive window inference reduces the restoration windows from four to two in this example. Under spatial coverage and boundary constraints, we balance token assignments across windows for restoration processing. GCA aggregates full-image context into a fixed-length conditioning sequence. Context retrieval uses the original image coordinates of local queries and global keys, preserving spatial relationships across independently processed restoration windows. Each target token has a unique primary owner, while narrow overlaps around assignment boundaries allow gradual blending with cosine weights. This limits duplicate computation while smoothing transitions between regions. Finally, the windows share the blended restoration latents at overlapping positions. We blend the decoded outputs using spatial weights and composite them into the original image. Detailed settings are provided in the supplementary material.

\paragraph{Deep edge probability divergence (DEPD).}
Local motion deblurring aims to recover edges and structural details consistent with those in the sharp reference image. However, the ill-posed nature of deblurring can lead to residual blur, including broadened edges and indistinct contours. Even visually sharp results may contain misaligned contours, distorted shapes, or incorrect details. We propose DEPD to evaluate structural recovery by measuring edge consistency between restored and sharp reference images.

We use a pretrained edge detector $E$ with frozen weights to extract edge probability maps $p$ and $\hat p$ from the full sharp reference $I_s$ and full restored image $\hat I_s$, respectively. Each probability indicates the likelihood of edge presence per pixel. We retain continuous probabilities to preserve detector prediction confidence and clip them to $[\epsilon,1-\epsilon]$, with $\epsilon=10^{-7}$, for numerical stability. We model edge presence and absence using Bernoulli distributions, $P_{x,y}=[p(x,y),1-p(x,y)]$, with $\hat P_{x,y}$ defined analogously. Under this formulation, probability mismatches capture both missing edges and spurious responses at once. Specifically, contour misalignment shifts response peaks away from their reference locations, while residual blur is expected to lower edge probabilities along the contours. To capture differences in edge position and response strength, we compute the reference-to-restoration Kullback--Leibler (KL) divergence using base-2 logarithms:
\begin{equation}
    d_{\mathrm{KL}}(x,y)
    =p\log_2\frac{p}{\hat p}
    +(1-p)\log_2\frac{1-p}{1-\hat p},
    \label{eq:edge_kl}
\end{equation}
where $p$ and $\hat p$ denote $p(x,y)$ and $\hat p(x,y)$, respectively. The divergence is zero when the distributions match, with larger values indicating greater disagreement between the restored and reference edge responses. Given a ground-truth blurry-region mask $M(x,y)\in[0,1]$ with nonzero total weight, we compute DEPD as the mask-weighted average:
\begin{equation}
    \mathrm{DEPD}
    =
    \frac{\sum_{x,y}M(x,y)\,d_{\mathrm{KL}}(x,y)}
         {\sum_{x,y}M(x,y)}.
    \label{eq:depd}
\end{equation}

\begin{table*}[t]
\setlength{\tabcolsep}{1pt}
\newcolumntype{C}{>{\centering\arraybackslash}X}
\small
\centering
\caption{Quantitative comparison on ReLoBlur and OMoBlur. DISTSw and LPIPSw are computed using ground-truth blur masks. The best result in each column is shown in \textbf{bold}. OMDNet* is retrained on OMoBlur with preprocessed training targets.}
\label{tab:quantitative_comparison}
\vspace{-2.5mm}
\begin{tabularx}{\textwidth}{l|*{6}{C}|*{6}{C}}
\toprule[0.15em]
\rowcolor{color2} & \multicolumn{6}{c|}{ReLoBlur} & \multicolumn{6}{c}{OMoBlur} \\
\rowcolor{color2} \multicolumn{1}{l|}{\multirow{-2}{*}{Methods}} & DISTS$\downarrow$ & DISTSw$\downarrow$ & LPIPS$\downarrow$ & LPIPSw$\downarrow$ & DEPD$\downarrow$ & FID$\downarrow$ & DISTS$\downarrow$ & DISTSw$\downarrow$ & LPIPS$\downarrow$ & LPIPSw$\downarrow$ & DEPD$\downarrow$ & FID$\downarrow$ \\
\midrule[0.15em]

DeblurGAN-v2~\cite{kupyn2019deblurganv2} & 0.0595 & 0.1293 & 0.1297 & 0.1913 & 0.1294 & 27.3247 & 0.1149 & 0.1877 & 0.1655 & 0.2315 & 0.1118 & 40.1284 \\
HINet~\cite{chen2021hinet} & 0.0586 & 0.1595 & 0.1434 & 0.2439 & 0.1460 & 30.4642 & 0.1428 & 0.2424 & 0.2372 & 0.3403 & 0.2343 & 54.7492 \\
Restormer~\cite{zamir2022restormer} & 0.0577 & 0.1507 & 0.1166 & 0.1988 & 0.1370 & 29.6268 & 0.1208 & 0.2137 & 0.1774 & 0.2819 & 0.1893 & 44.0000 \\
Uformer-B~\cite{wang2022uformer} & 0.0560 & 0.1264 & 0.1554 & 0.1990 & 0.1419 & 30.9178 & 0.1183 & 0.2024 & 0.1797 & 0.2625 & 0.1686 & 42.2317 \\
LBAG~\cite{li2023reloblur} & 0.0980 & 0.1654 & 0.2054 & 0.2603 & 0.1127 & 22.9745 & 0.1268 & 0.2180 & 0.1602 & 0.2795 & 0.2589 & 45.2207 \\
LMD-ViT~\cite{li2024lmdvit} & 0.0939 & 0.1604 & 0.1907 & 0.2405 & 0.1096 & 20.1254 & 0.1124 & 0.1948 & 0.1370 & 0.2423 & 0.2418 & 38.3797 \\
DeblurDiff~\cite{kong2025deblurdiff} & 0.0993 & 0.1422 & 0.2104 & 0.2308 & 0.1276 & 31.6939 & 0.1419 & 0.1888 & 0.2489 & 0.2691 & 0.0952 & 45.9628 \\
M2AENet~\cite{shang2025m2aenet} & 0.0963 & 0.1637 & 0.2068 & 0.2501 & 0.0966 & 20.8837 & 0.1128 & 0.2007 & 0.1372 & 0.2492 & 0.2456 & 38.1292 \\
DeMoE~\cite{feijoo2026demoe} & 0.1068 & 0.1883 & 0.2193 & 0.2841 & 0.1500 & 26.9744 & 0.1255 & 0.2344 & 0.1532 & 0.2861 & 0.2611 & 45.3584 \\
OMDNet*~\cite{yu2026omoblur} & 0.0497 & 0.1273 & 0.1053 & 0.1860 & 0.1275 & 23.8536 & 0.0579 & 0.1098 & 0.0606 & 0.0949 & 0.0421 & 18.2154 \\
\midrule

\textbf{LoCoFlow} (ours) & \textbf{0.0323} & \textbf{0.0779} & \textbf{0.0830} & \textbf{0.1221} & \textbf{0.0652} & \textbf{15.0871} & \textbf{0.0446} & \textbf{0.0783} & \textbf{0.0563} & \textbf{0.0818} & \textbf{0.0335} & \textbf{16.0717} \\

\bottomrule[0.15em]
\end{tabularx}

\vspace{-3.5mm}

\end{table*}

\begin{figure}[t]
    \centering
    \includegraphics[width=\linewidth]{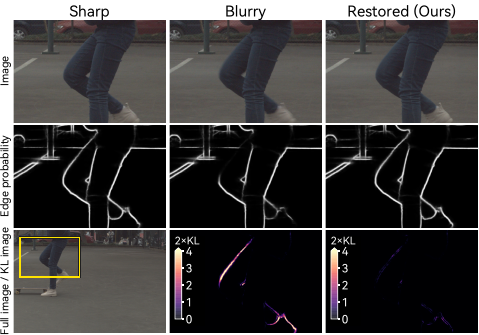} \vspace{-6.5mm}
    \caption{Deep edge probability divergence (DEPD). Image crops and corresponding edge probability maps compare sharp, blurry, and restored images. Masked pixel-wise KL maps reveal reduced edge-response discrepancies after restoration relative to the sharp reference. KL maps are scaled by a factor of two for visualization.}\vspace{-5.5mm}
    \label{fig:inference_depd_edge}
\end{figure}

As shown in Fig.~\ref{fig:inference_depd_edge}, we compare the edge probability maps and KL heatmaps of the blurry input and restored result against the sharp reference. Edge responses along object contours vary with orientation in the blurry input, with some remaining intact and others weakening around the bent knee. This behavior is consistent with motion blur formation. Contours perpendicular to the motion direction undergo stronger blur and exhibit weaker edge responses. As their orientation becomes more parallel to the motion direction, the normal motion component decreases, yielding sharper edges and more complete responses. These edge-response discrepancies therefore yield elevated KL values along parts of the leg and shoe contours. After restoration, the leg contours produce more continuous responses that better match the sharp reference, accompanied by lower KL values in the corresponding regions. These visualizations illustrate how DEPD localizes edge-structure discrepancies and captures changes after restoration.

\section{Experiments}

\vspace{-1mm}
\subsection{Experimental settings}
\vspace{-1mm}
\paragraph{Datasets.}
We train and evaluate LoCoFlow separately on ReLoBlur~\cite{li2023reloblur} and OMoBlur~\cite{yu2026omoblur}, as their sharp references correspond to different exposure times. \textbf{For ReLoBlur,} we follow the official split of 2,010 training pairs and 395 test pairs, train on random $1024\times1024$ crops, and evaluate at the original resolution using mask-adaptive window inference (Sec.~\ref{sec:iqa}). \textbf{For OMoBlur,} we follow the official split of 18,910 training pairs and 1,354 test pairs. Since sharp references are noisier than blurry inputs, we apply the same offline reference preprocessing to training targets and test references to reduce noise, keeping blurry inputs unchanged. Training uses random crops of width 1024 and height 360. Testing uses mask-based local restoration at the original $1920\times360$ resolution. Dataset analysis and preprocessing details are provided in the supplementary material.

\vspace{-4mm}
\paragraph{Evaluation metrics.}
We use DISTS~\cite{ding2020dists} and LPIPS~\cite{zhang2018lpips} to measure perceptual differences between restored and sharp reference images. For local quality, DISTSw and LPIPSw use blur masks to weight feature statistics and feature distance maps, respectively. DEPD with PiDiNet~\cite{su2021pidinet} assesses edge-structure consistency, while FID~\cite{heusel2017fid} measures distributional differences between restored and sharp images.

\begin{figure*}[t]
    \centering
    \begingroup
    \sffamily\fontsize{7.5}{8}\selectfont
    \setlength{\tabcolsep}{0pt}
    \setlength{\parskip}{0pt}
    \renewcommand{\arraystretch}{0}

    \def\cropW{52.04453pt}
    \def\rowH{40.03717pt}
    \par\nointerlineskip
    \begin{tabular}{@{}c@{\hspace{3pt}}*{7}{c@{\hspace{2.5pt}}}c@{}}
    \includegraphics[width=60pt,height=\rowH]{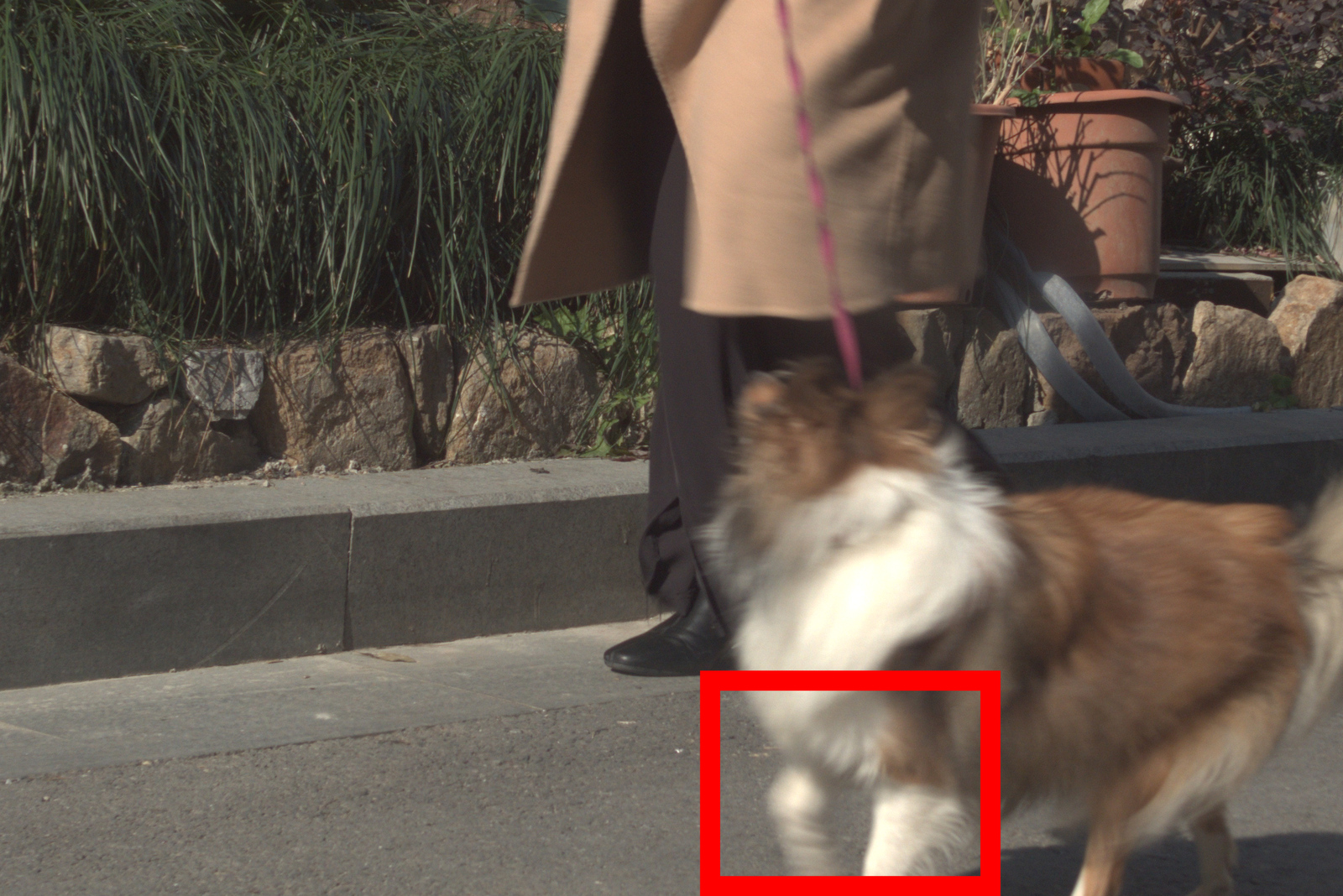} &
    \includegraphics[width=\cropW,height=\rowH]{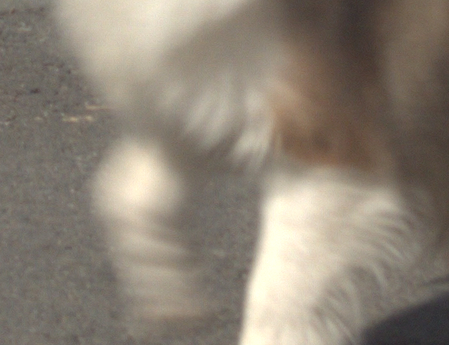} &
    \includegraphics[width=\cropW,height=\rowH]{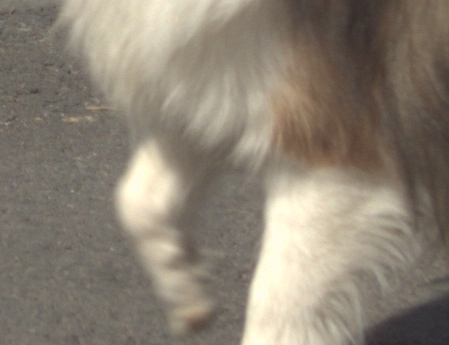} &
    \includegraphics[width=\cropW,height=\rowH]{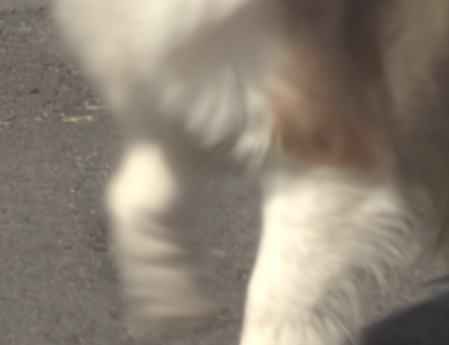} &
    \includegraphics[width=\cropW,height=\rowH]{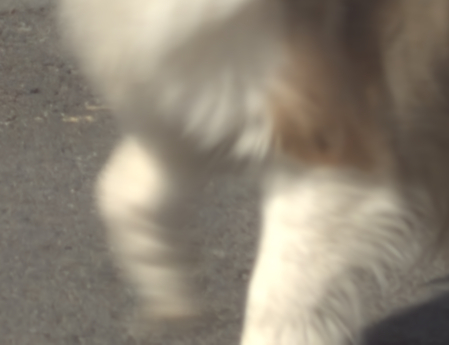} &
    \includegraphics[width=\cropW,height=\rowH]{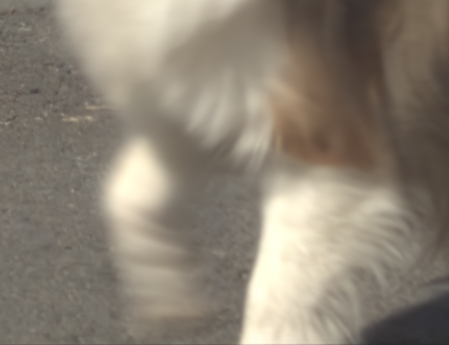} &
    \includegraphics[width=\cropW,height=\rowH]{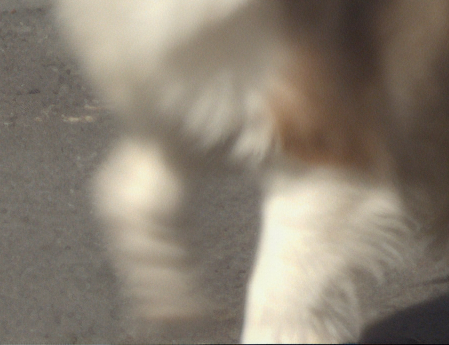} &
    \includegraphics[width=\cropW,height=\rowH]{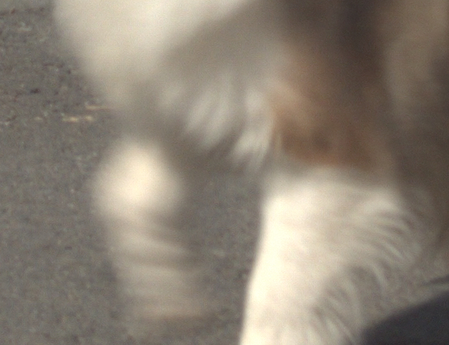} &
    \includegraphics[width=\cropW,height=\rowH]{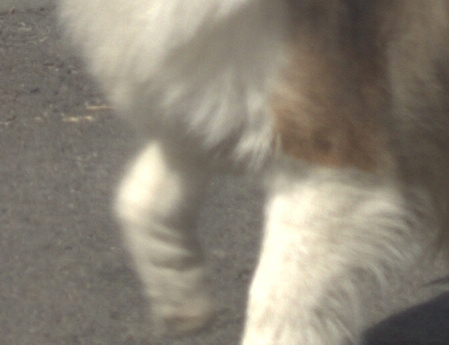} \\[0.5pt]
    \multicolumn{2}{c}{\strut Full input (ReLoBlur) / Blur} & \strut GT & \strut LBAG & \strut LMD-ViT &
    \strut M2AENet & \strut DeblurDiff & \strut OMDNet$^{*}$ & \strut LoCoFlow
    \end{tabular}\par

    \def\cropW{52.04453pt}
    \def\rowH{40.03717pt}
    \par\nointerlineskip
    \begin{tabular}{@{}c@{\hspace{3pt}}*{7}{c@{\hspace{2.5pt}}}c@{}}
    \includegraphics[width=60pt,height=\rowH]{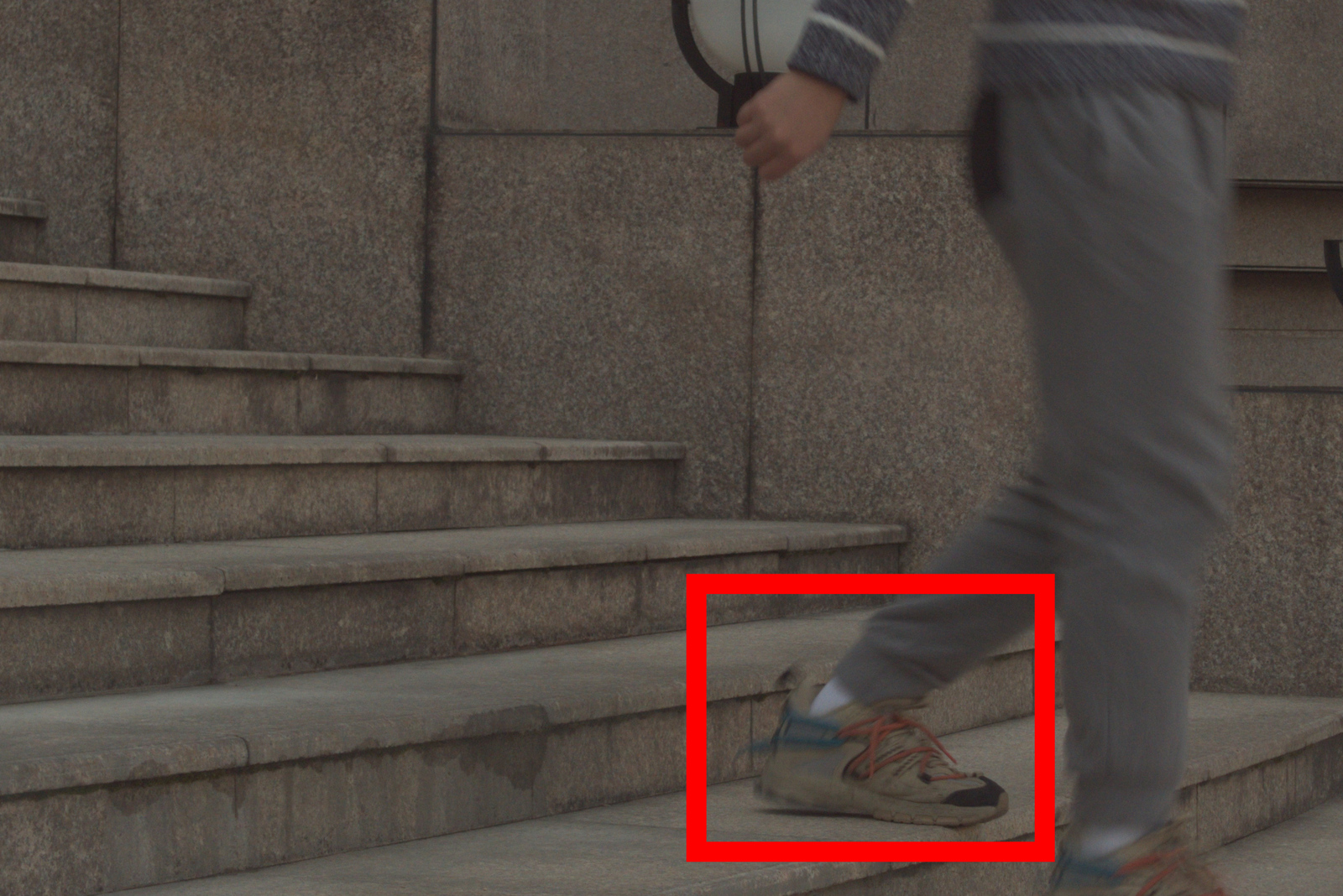} &
    \includegraphics[width=\cropW,height=\rowH]{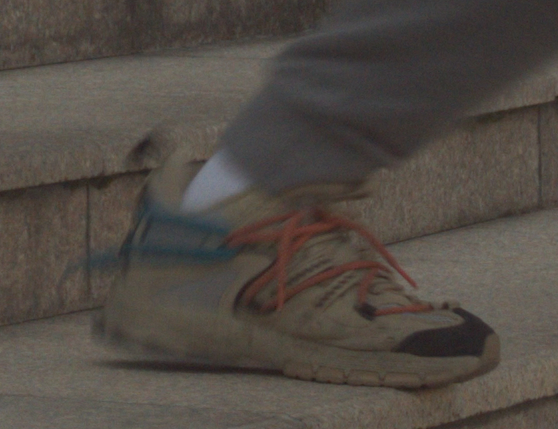} &
    \includegraphics[width=\cropW,height=\rowH]{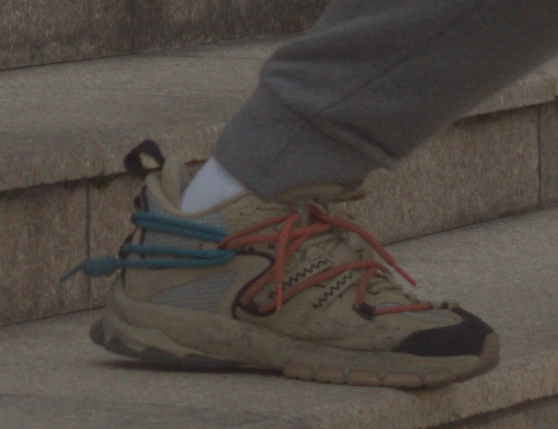} &
    \includegraphics[width=\cropW,height=\rowH]{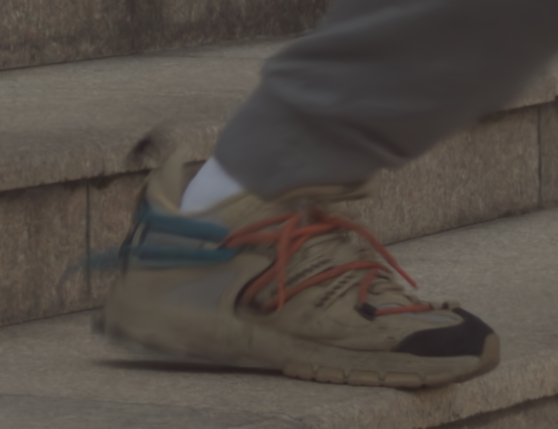} &
    \includegraphics[width=\cropW,height=\rowH]{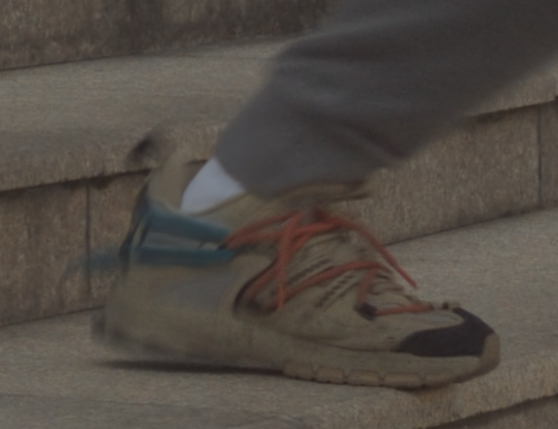} &
    \includegraphics[width=\cropW,height=\rowH]{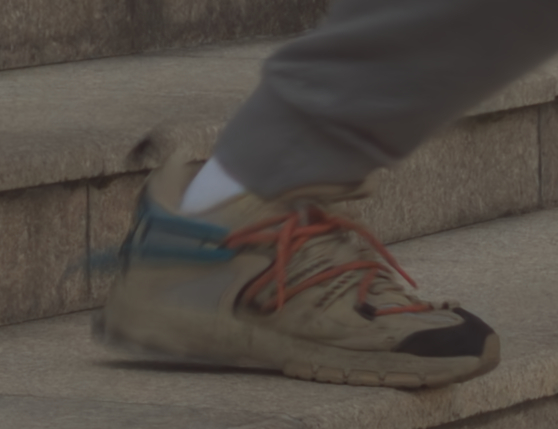} &
    \includegraphics[width=\cropW,height=\rowH]{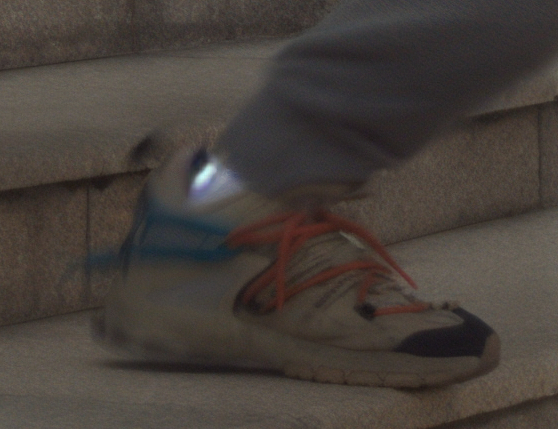} &
    \includegraphics[width=\cropW,height=\rowH]{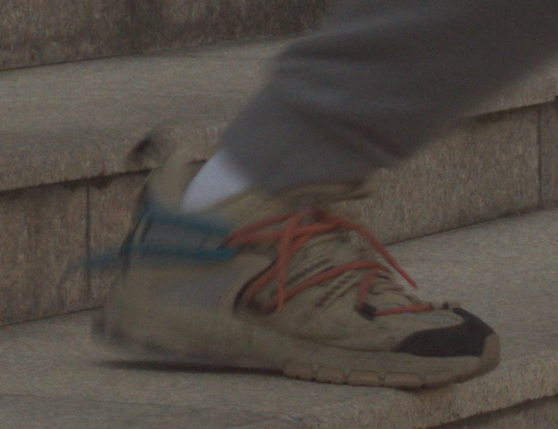} &
    \includegraphics[width=\cropW,height=\rowH]{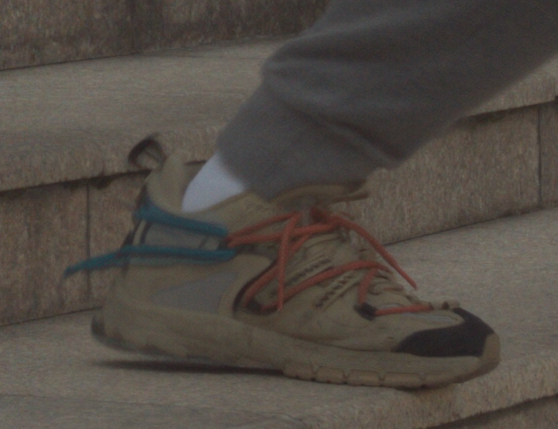} \\[0.5pt]
    \multicolumn{2}{c}{\strut Full input (ReLoBlur) / Blur} & \strut GT & \strut LBAG & \strut LMD-ViT &
    \strut M2AENet & \strut DeblurDiff & \strut OMDNet$^{*}$ & \strut LoCoFlow
    \end{tabular}\par
    \vspace{1.5pt}

    \def\cropW{42.22001pt}
    \def\rowH{44.70354pt}
    \par\nointerlineskip
    \begin{tabular}{@{}c@{\hspace{3pt}}*{8}{c@{\hspace{2.5pt}}}c@{}}
    \begin{tabular}[b]{@{}c@{}}
        \includegraphics[width=93.87612pt,height=17.60177pt]{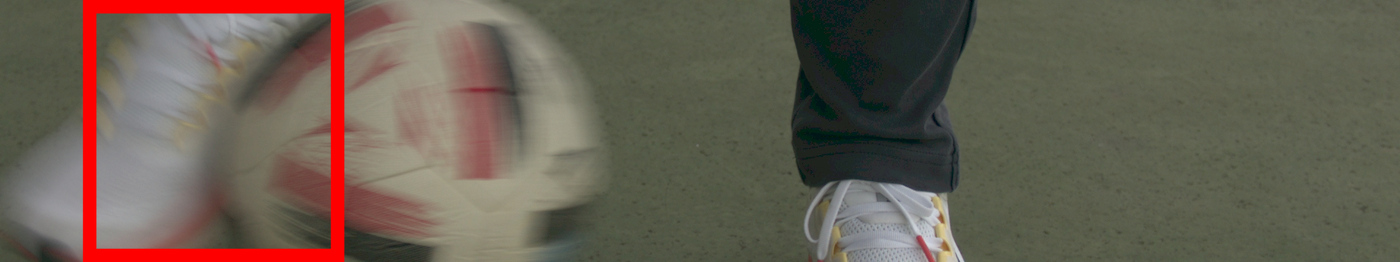} \\[0.5pt]
        \strut Full input (OMoBlur) \\[1pt]
        \includegraphics[width=93.87612pt,height=17.60177pt]{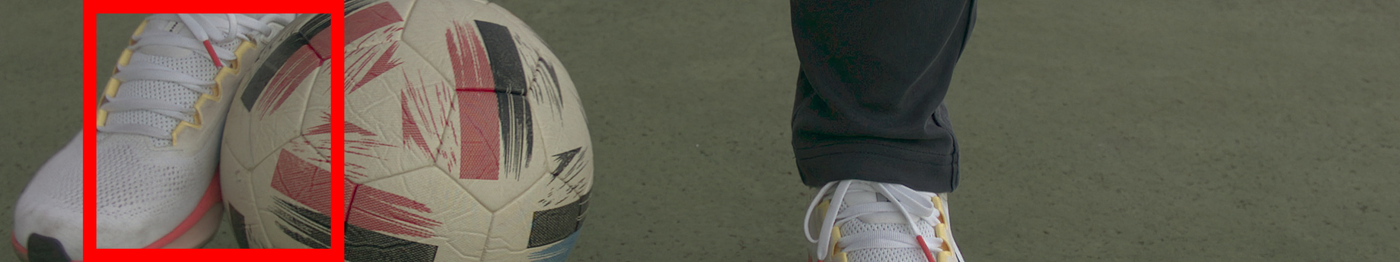}
    \end{tabular} &
    \includegraphics[width=\cropW,height=\rowH]{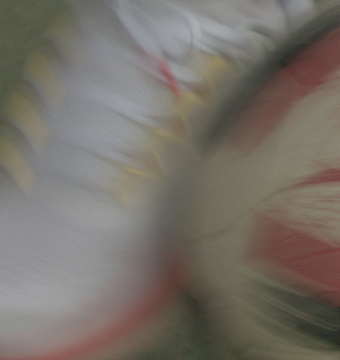} &
    \includegraphics[width=\cropW,height=\rowH]{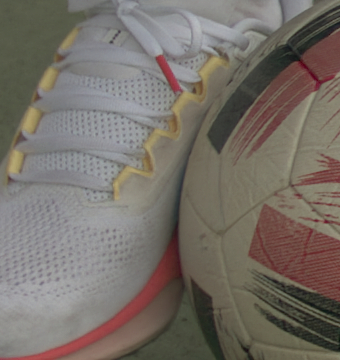} &
    \includegraphics[width=\cropW,height=\rowH]{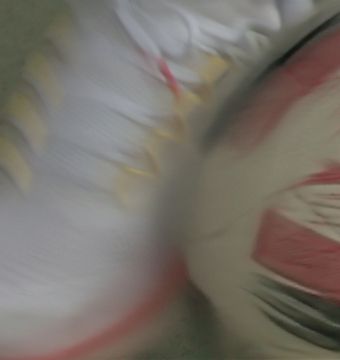} &
    \includegraphics[width=\cropW,height=\rowH]{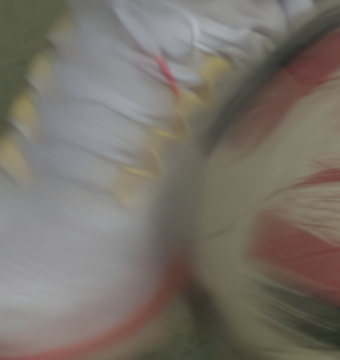} &
    \includegraphics[width=\cropW,height=\rowH]{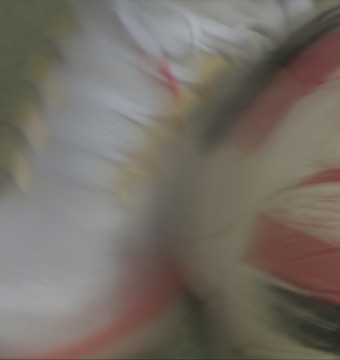} &
    \includegraphics[width=\cropW,height=\rowH]{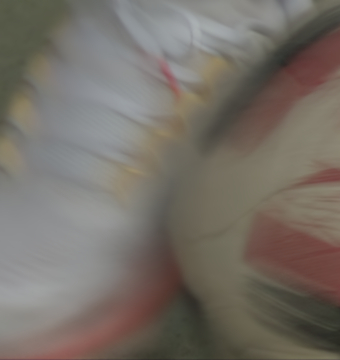} &
    \includegraphics[width=\cropW,height=\rowH]{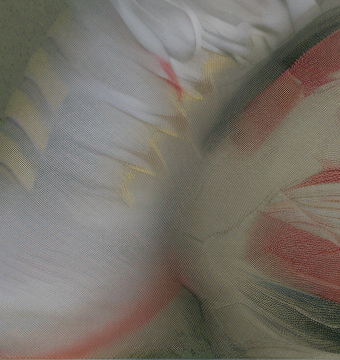} &
    \includegraphics[width=\cropW,height=\rowH]{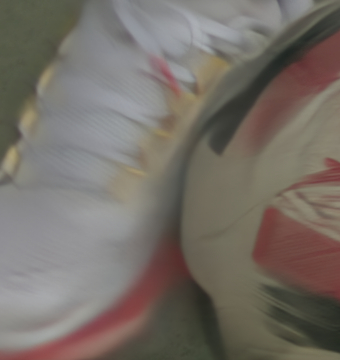} &
    \includegraphics[width=\cropW,height=\rowH]{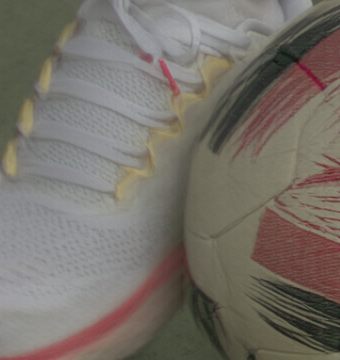} \\[0.5pt]
    \strut Full GT &
    \strut Blur & \strut GT & \strut Uformer-B & \strut LBAG &
    \strut LMD-ViT & \strut M2AENet & \strut DeblurDiff & \strut OMDNet$^{*}$ &
    \strut LoCoFlow
    \end{tabular}\par

    \def\cropW{42.22001pt}
    \def\rowH{44.70354pt}
    \par\nointerlineskip
    \begin{tabular}{@{}c@{\hspace{3pt}}*{8}{c@{\hspace{2.5pt}}}c@{}}
    \begin{tabular}[b]{@{}c@{}}
        \includegraphics[width=93.87612pt,height=17.60177pt]{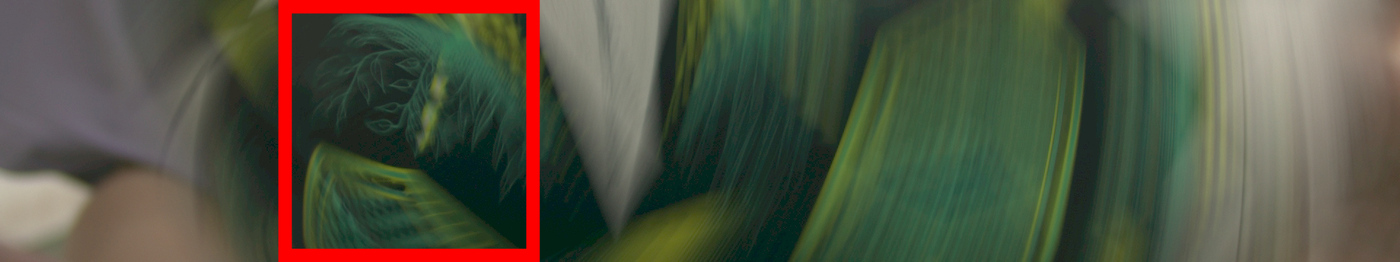} \\[0.5pt]
        \strut Full input (OMoBlur) \\[1pt]
        \includegraphics[width=93.87612pt,height=17.60177pt]{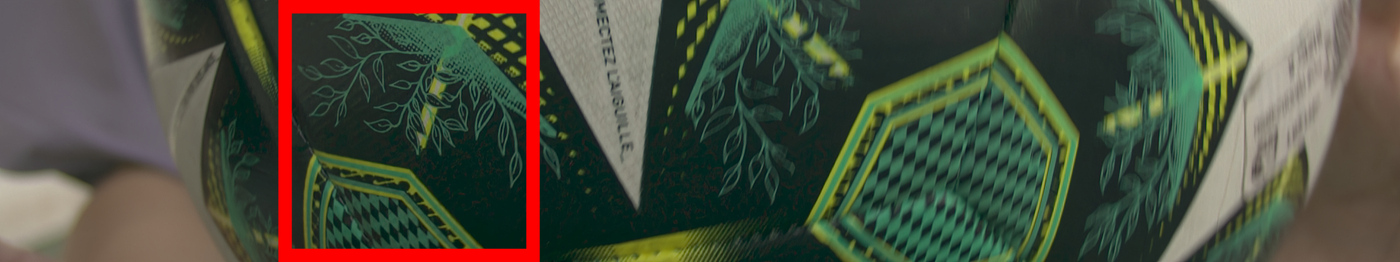}
    \end{tabular} &
    \includegraphics[width=\cropW,height=\rowH]{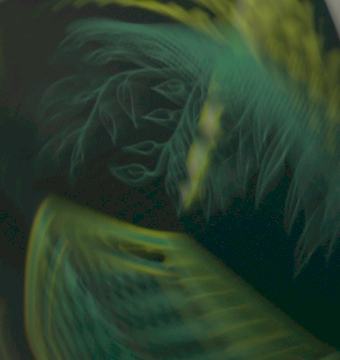} &
    \includegraphics[width=\cropW,height=\rowH]{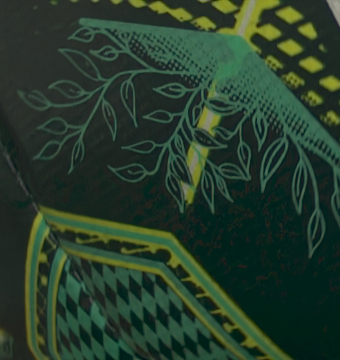} &
    \includegraphics[width=\cropW,height=\rowH]{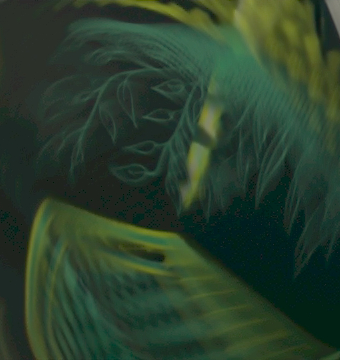} &
    \includegraphics[width=\cropW,height=\rowH]{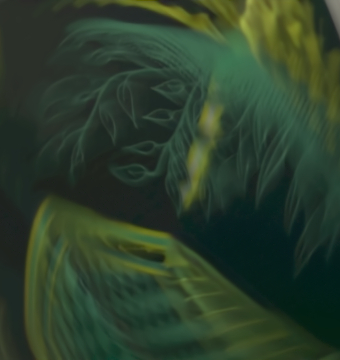} &
    \includegraphics[width=\cropW,height=\rowH]{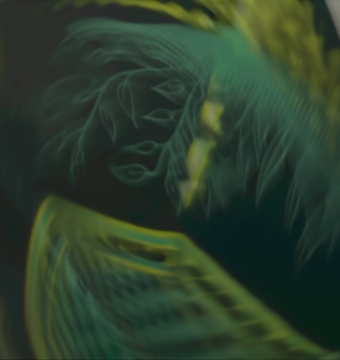} &
    \includegraphics[width=\cropW,height=\rowH]{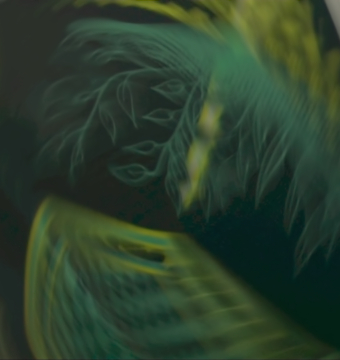} &
    \includegraphics[width=\cropW,height=\rowH]{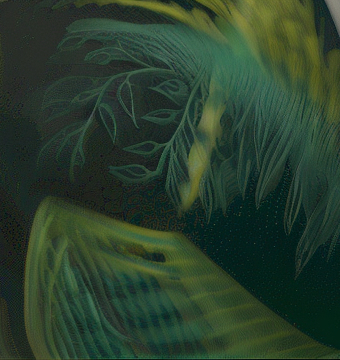} &
    \includegraphics[width=\cropW,height=\rowH]{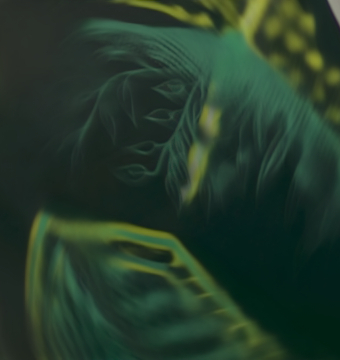} &
    \includegraphics[width=\cropW,height=\rowH]{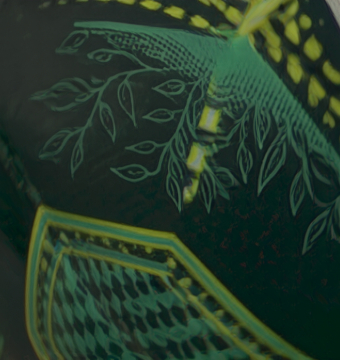} \\[0.5pt]
    \strut Full GT &
    \strut Blur & \strut GT & \strut Uformer-B & \strut LBAG &
    \strut LMD-ViT & \strut M2AENet & \strut DeblurDiff & \strut OMDNet$^{*}$ &
    \strut LoCoFlow
    \end{tabular}\par
    \vspace{1.5pt}

    \def\cropW{52.48203pt}
    \def\rowH{42.37500pt}
    \par\nointerlineskip
    \begin{tabular}{@{}c@{\hspace{3pt}}*{7}{c@{\hspace{2.5pt}}}c@{}}
    \includegraphics[width=56.5pt,height=\rowH]{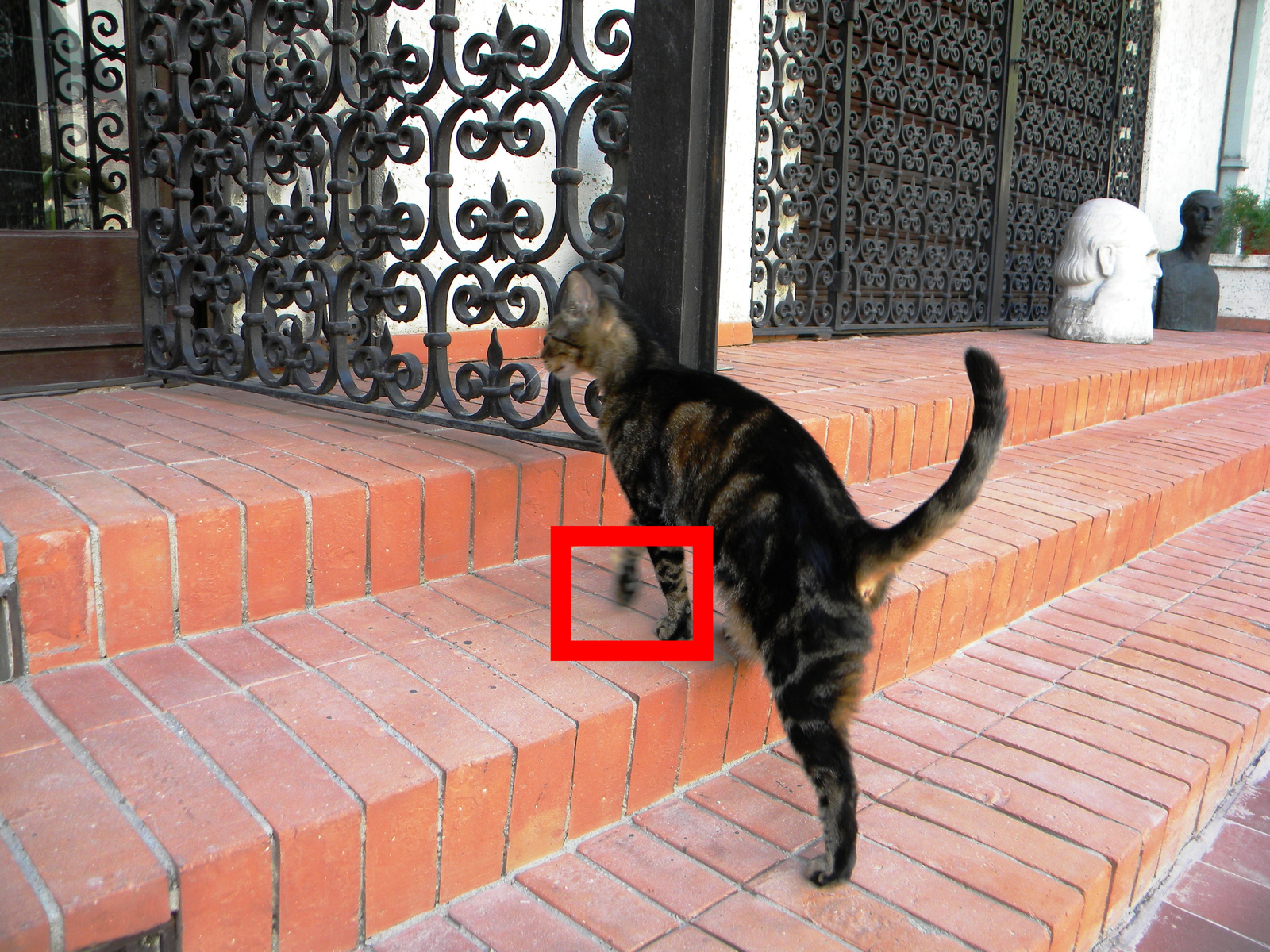} &
    \includegraphics[width=\cropW,height=\rowH]{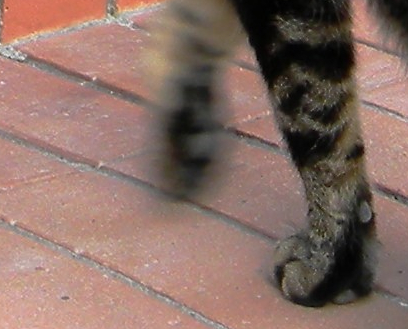} &
    \includegraphics[width=\cropW,height=\rowH]{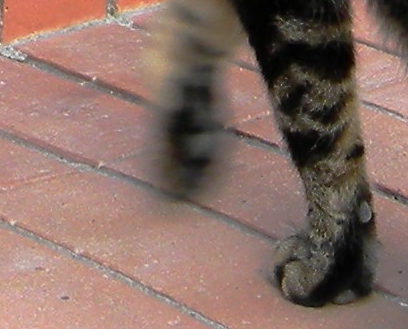} &
    \includegraphics[width=\cropW,height=\rowH]{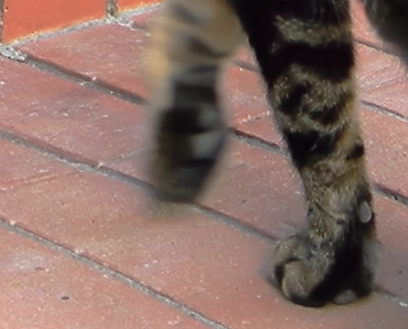} &
    \includegraphics[width=\cropW,height=\rowH]{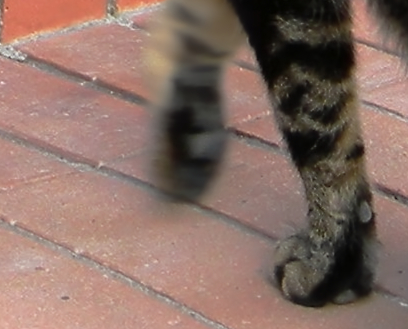} &
    \includegraphics[width=\cropW,height=\rowH]{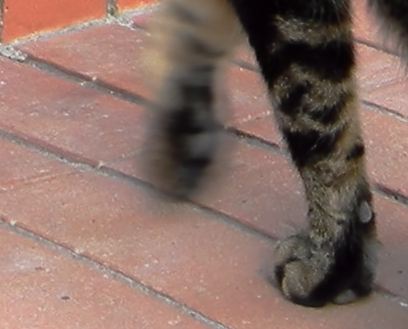} &
    \includegraphics[width=\cropW,height=\rowH]{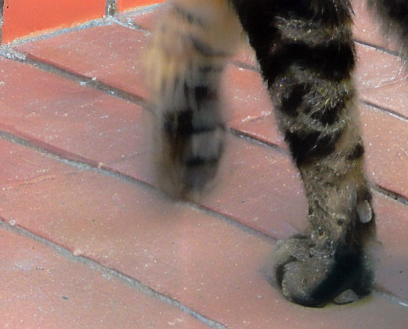} &
    \includegraphics[width=\cropW,height=\rowH]{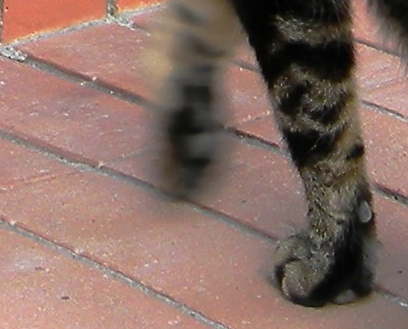} &
    \includegraphics[width=\cropW,height=\rowH]{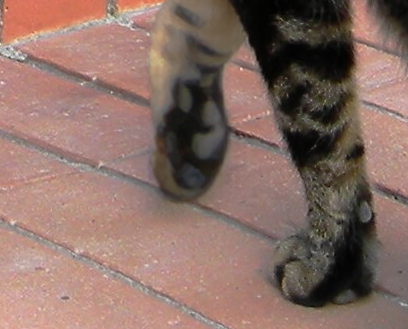} \\[0.5pt]
    \multicolumn{2}{@{}c@{\hspace{2.5pt}}}{\strut Full input (3,648$\times$2,736) Blur} &
    \strut Restormer & \strut LBAG & \strut LMD-ViT & \strut M2AENet &
    \strut DeblurDiff & \strut OMDNet$^{*}$ & \strut LoCoFlow
    \end{tabular}\par

    \def\cropW{52.48203pt}
    \def\rowH{31.78249pt}
    \par\nointerlineskip
    \begin{tabular}{@{}c@{\hspace{3pt}}*{7}{c@{\hspace{2.5pt}}}c@{}}
    \includegraphics[width=56.5pt,height=\rowH]{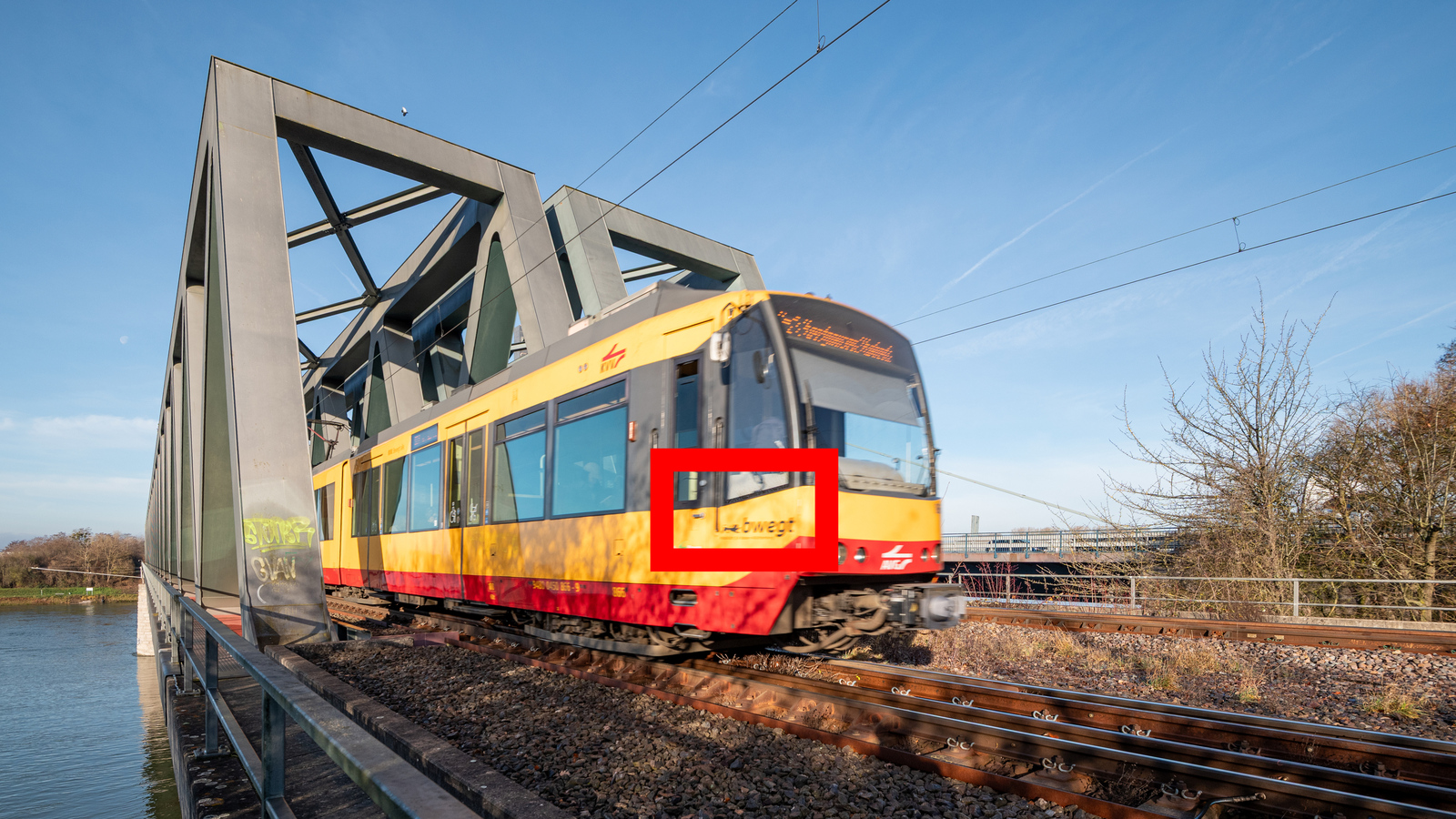} &
    \includegraphics[width=\cropW,height=\rowH]{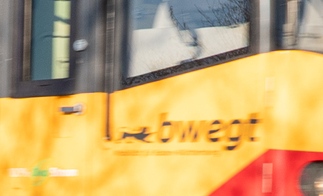} &
    \includegraphics[width=\cropW,height=\rowH]{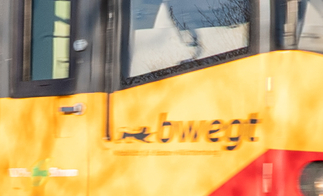} &
    \includegraphics[width=\cropW,height=\rowH]{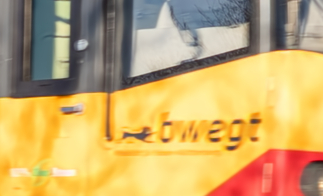} &
    \includegraphics[width=\cropW,height=\rowH]{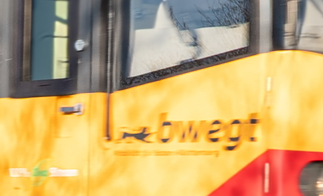} &
    \includegraphics[width=\cropW,height=\rowH]{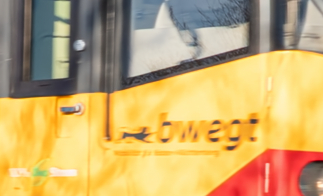} &
    \includegraphics[width=\cropW,height=\rowH]{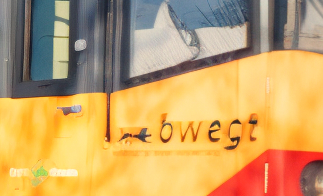} &
    \includegraphics[width=\cropW,height=\rowH]{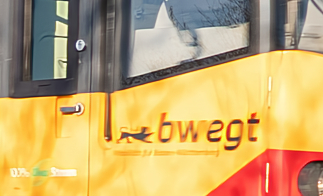} &
    \includegraphics[width=\cropW,height=\rowH]{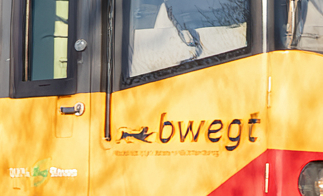} \\[0.5pt]
    \multicolumn{2}{@{}c@{\hspace{2.5pt}}}{\strut Full input (2,855$\times$1,606) Blur} &
    \strut Restormer & \strut LBAG & \strut LMD-ViT & \strut M2AENet &
    \strut DeblurDiff & \strut OMDNet$^{*}$ & \strut LoCoFlow
    \end{tabular}\par

    \endgroup
    \vspace{-3mm}
    \caption{Qualitative comparisons on ReLoBlur, OMoBlur, and real-world images, whose resolutions are shown beside ``Full input''.}
    \vspace{-6mm}
    \label{fig:qualitative_realworld}
\end{figure*}

\vspace{-4mm}
\paragraph{Implementation details.}
We use FLUX.2-klein-base-4B~\cite{flux-2-2025} as the pretrained generative backbone with rank-16 low-rank adaptation (LoRA)~\cite{hu2022lora}. Both stages use AdamW~\cite{loshchilov2018AdamW} with $\beta_1=0.9$, $\beta_2=0.999$, weight decay $0.01$, and learning rates of $5\times10^{-6}$ for trainable backbone parameters and $10^{-4}$ for additional parameters. Stage 2 starts from the 50K Stage 1 checkpoint and runs for 50K iterations on ReLoBlur and 100K on OMoBlur. Training uses 4 NVIDIA A6000 GPUs with a batch size of 4. The inference blur segmentation threshold is 0.25. For high-resolution images, full-image scanning uses $1024\times1024$ windows overlapping by 128 pixels.

\paragraph{Compared methods.}
We compare LoCoFlow with DeblurGAN-v2~\cite{kupyn2019deblurganv2}, HINet~\cite{chen2021hinet}, Restormer~\cite{zamir2022restormer}, Uformer-B~\cite{wang2022uformer}, DeblurDiff~\cite{kong2025deblurdiff}, DeMoE~\cite{feijoo2026demoe}, LBAG~\cite{li2023reloblur}, LMD-ViT~\cite{li2024lmdvit}, M2AENet~\cite{shang2025m2aenet}, and OMDNet*~\cite{yu2026omoblur}. OMDNet* is retrained on OMoBlur with preprocessed training targets. All results use the same evaluation protocols.

\subsection{Main results}
\paragraph{Validation of DEPD.}
We conduct 1,000 pairwise human evaluations on ReLoBlur and measure metric agreement using 807 comparisons with clear preferences. Motivated by the exposure-dependent trade-off between blur and noise~\cite{dahary2021digital}, we evaluate blur ordering under noise. We randomly sample 200 reference images from the OMoBlur training set. We use their real blurry images formed from 7, 11, and 15 frames. We generate synthetic blur using horizontal kernels of 7, 15, and 23 pixels. Spatially correlated Gaussian noise~\cite{jang2021c2n} decreases as blur increases, with noise levels of 10/5/0 and 15/10/5. Ordering accuracy is the proportion of pairwise comparisons matching the predefined blur order across the three levels. We evaluate Sobel gradient magnitudes and Canny~\cite{canny1986computational} binary edges using MSE against their reference maps. All metrics use ground-truth blur masks for foreground evaluation. In Tab.~\ref{tab:metric_validation}, DEPD achieves the highest human agreement and blur ordering accuracy across the four settings. The ReLoBlur example illustrates DEPD's agreement with human preference.

\begin{table}[t]
\centering
\small
\caption{Human preference agreement and blur ordering accuracy. Noise levels decrease as blur increases. Sobel and Canny use masked edge-map MSE. All metrics use ground-truth masks.} \vspace{-3mm}
\label{tab:metric_validation}

\begin{minipage}{\linewidth}
\centering
\footnotesize
\setlength{\tabcolsep}{0pt}
\renewcommand{\arraystretch}{0.85}
\begin{tabular}{@{}
    >{\centering\arraybackslash}p{0.29\linewidth}
    @{\hspace{2pt}}
    >{\centering\arraybackslash}p{0.29\linewidth}
    @{\hspace{2pt}}
    >{\centering\arraybackslash}p{0.29\linewidth}
    @{}}
\includegraphics[width=\linewidth]{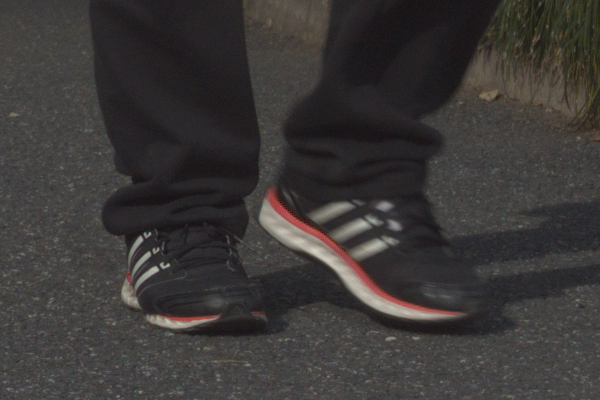} &
\includegraphics[width=\linewidth]{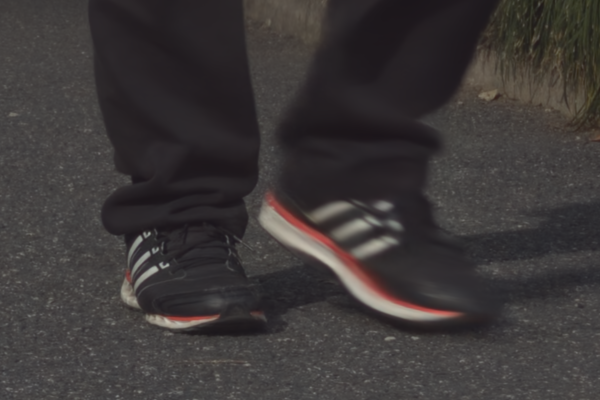} &
\includegraphics[width=\linewidth]{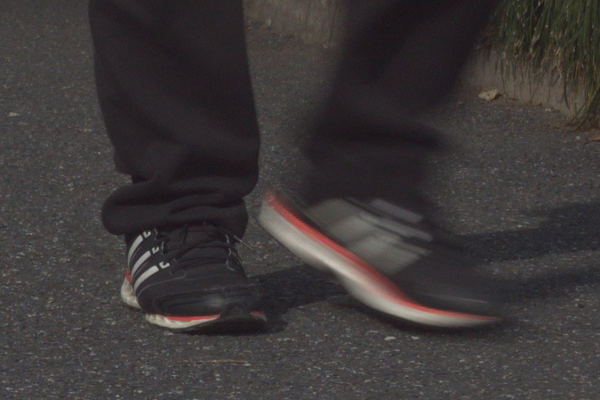}
\\[-1pt]
GT (ReLoBlur) & M2AENet & Restormer
\\[-1pt]
DEPD$\downarrow$\,/\,DISTSw$\downarrow$ &
\textbf{0.0409}\,/\,0.2225 &
0.1013\,/\,\textbf{0.1389}
\\
\end{tabular}
\end{minipage}\par

\begin{minipage}{\linewidth}
\centering
\small
\setlength{\tabcolsep}{3pt}
\setlength{\aboverulesep}{0pt}
\setlength{\belowrulesep}{0pt}
\renewcommand{\arraystretch}{0.95}
\begin{tabular}{l|c|cccc}
\toprule
\rowcolor{color2}
& & \multicolumn{4}{c}{Blur Ordering Acc. $\uparrow$ (\%)} \\
\rowcolor{color2}
& & \multicolumn{2}{c}{Real Blur}
  & \multicolumn{2}{c}{Synthetic Blur} \\
\rowcolor{color2}
\multirow{-3}{*}{Metric} &
\multirow{-3}{*}{\shortstack{Human\\Agree.$\uparrow$\\(\%)}} &
10/5/0 & 15/10/5 & 10/5/0 & 15/10/5 \\
\midrule
PSNRw
& 54.89 & 54.33 & 18.00 & 65.83 & 29.00 \\
SSIMw~\cite{wang2004ssim}
& 57.99 & 1.83 & 0.33 & 3.83 & 2.33 \\
Sobel
& 53.04 & 47.17 & 12.00 & 61.50 & 20.17 \\
Canny~\cite{canny1986computational}
& 41.14 & 33.17 & 4.00 & 49.67 & 7.17 \\
LPIPSw~\cite{zhang2018lpips}
& 64.44 & 0.83 & 0.33 & 4.67 & 11.83 \\
DISTSw~\cite{ding2020dists}
& 66.79 & 4.83 & 0.83 & 38.17 & 20.33 \\
\midrule
\addlinespace[1pt]
DEPD (Ours)
& \textbf{80.05}
& \textbf{72.67}
& \textbf{83.50}
& \textbf{98.50}
& \textbf{99.50} \\
\bottomrule
\end{tabular}
\end{minipage}\vspace{-6mm}

\end{table}

\paragraph{Quantitative comparisons.} Table~\ref{tab:quantitative_comparison} reports results on ReLoBlur and OMoBlur. LoCoFlow performs best across all six metrics on both datasets. Lower DISTS and LPIPS scores indicate improved perceptual quality. The lowest DEPD and FID scores suggest better edge consistency and feature distributions closer to those of sharp images, respectively. LoCoFlow achieves substantially lower DISTSw and LPIPSw scores than the best competing method on each dataset, suggesting that its reconstructions in blurred regions are perceptually closer to sharp reference images.

\paragraph{Qualitative comparison.}
Figure~\ref{fig:qualitative_realworld} compares results on ReLoBlur, OMoBlur, and real-world photographs. \textbf{On ReLoBlur}, LoCoFlow recovers clearer shoe contours and finer fur details around moving animal limbs. \textbf{On OMoBlur}, it produces more distinct mesh textures on the shoe upper and patterns on the ball surface, while several competing methods retain residual blur or oversmoothed textures. OMDNet$^{*}$ recovers the main structures but leaves finer patterns less distinct. \textbf{On real-world photographs}, LoCoFlow produces a more distinct moving-leg contour and paw outline in the cat example. In the tram example, it reduces smearing around the lettering and recovers clearer character boundaries and window-frame edges. These examples illustrate its applicability to high-resolution real-world motion blur beyond paired benchmarks. Additional results are provided in the supplementary material.

\begin{figure}[t]
    \centering
    \setlength{\tabcolsep}{0pt}{\scriptsize
    \begin{tabular}{@{}c@{\hspace{1pt}}c@{}}
        \begin{tabular}[b]{@{}c@{}}
            \includegraphics[width=0.452\linewidth]{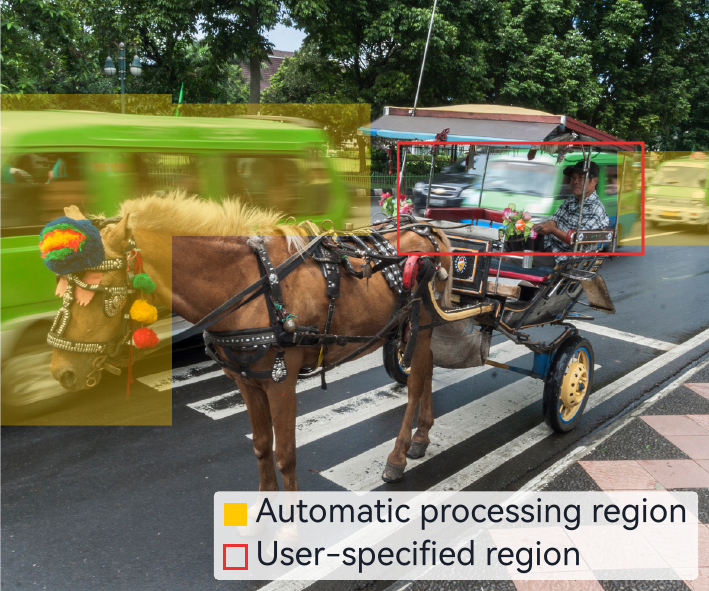} \\[-1pt]
            Full input and processing regions
        \end{tabular}
        &
        \begin{tabular}[b]{@{}c@{\hspace{1pt}}c@{}}
            \includegraphics[width=0.269\linewidth]{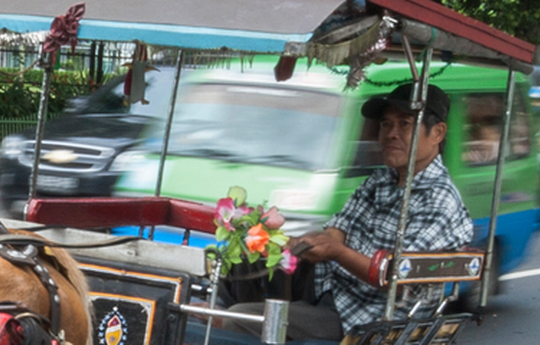} &
            \includegraphics[width=0.269\linewidth]{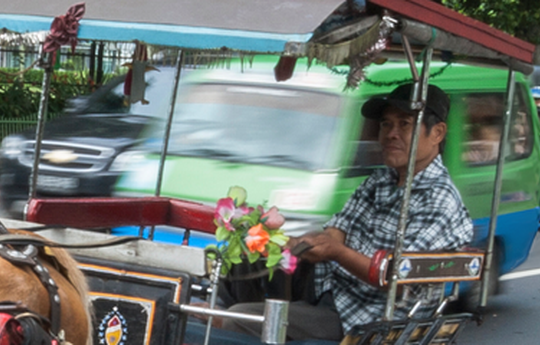} \\[-2pt]
            Local Blur & Automatic \\
            \includegraphics[width=0.269\linewidth]{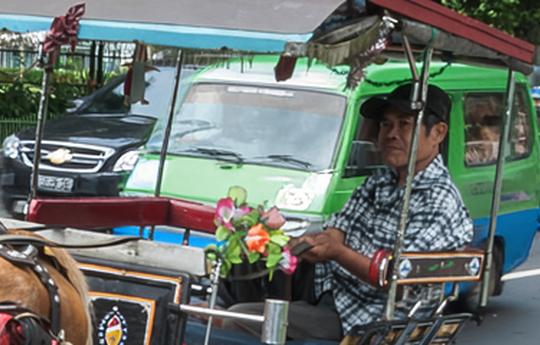} &
            \includegraphics[width=0.269\linewidth]{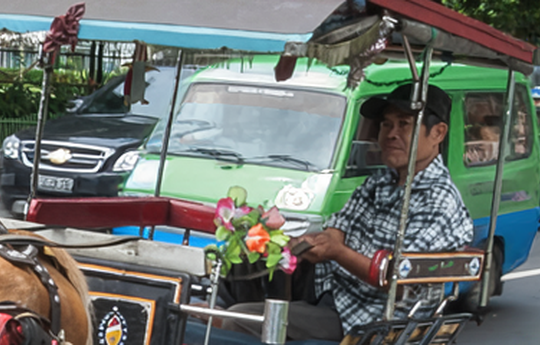} \\[-1pt]
            Dense restoration & User-augmented
        \end{tabular}
    \end{tabular}} \vspace{-3mm}
\caption{Region-controllable restoration. A user-specified region enables recovery of motion blur missed by automatic localization while retaining efficient local processing.} \vspace{-6mm}
    \label{fig:region_control}
\end{figure}

\subsection{Ablation}
\paragraph{Region-controllable restoration and inference efficiency.}
The predicted processing regions cover 98.36\% and 98.02\% of annotated blurry pixels on OMoBlur and ReLoBlur, respectively. Figure~\ref{fig:layer_analysis} shows effective shallow localization and stronger blur sensitivity in deeper features. This sensitivity supports local restoration beyond the regions selected by the shallow head, motivating the decoupling of region prediction and restoration. Figure~\ref{fig:region_control} demonstrates this capability on a real-world photograph. Both dense restoration and a user-specified box recover the additional blurry area, while the latter retains local processing. Users can also exclude regions to preserve desired motion blur.

Table~\ref{tab:inference_strategies} compares dense, sliding-window, and mask-adaptive inference (Sec.~\ref{sec:iqa}). Quality metrics and average window counts use all ReLoBlur test images. We time the first $2{,}152\times1{,}436$ image on a single NVIDIA RTX A6000 GPU. Mask-adaptive inference reduces window counts and runtime versus sliding-window and dense inference, with slightly higher DISTSw and DEPD. Adaptive selection reduces DiT processing and decoding calls, while repeated scan-window encoding leaves room for acceleration. We explore a lightweight latent-compatible encoder to reduce scanning overhead without retraining the restoration model, as detailed in the supplementary material.

\begin{table}[t]
\centering
\small
\setlength{\tabcolsep}{2pt}
\renewcommand{\arraystretch}{1}
\caption{Comparison of inference strategies on ReLoBlur. Win. denotes the average number of restoration windows per image. Runtime is measured on the first test image.} \vspace{-3mm}
\label{tab:inference_strategies}
\begin{tabular}{l|ccccc}
\toprule
\rowcolor{color2} Inference & Win.$\downarrow$ & Time (s)$\downarrow$ & DISTSw$\downarrow$ & DEPD$\downarrow$ & FID$\downarrow$ \\
\midrule
Dense & 6.00 & 6.334 & 0.0772 & 0.0620 & 15.3964 \\
Sliding-window & 5.42 & 3.313 & 0.0775 & 0.0623 & 14.9266 \\
Mask-adaptive & 2.42 & 1.609 & 0.0779 & 0.0652 & 15.0871 \\
\bottomrule
\end{tabular} \vspace{-3mm}

\end{table}

\begin{table}[t]
\centering
\small
\setlength{\tabcolsep}{2pt}
\renewcommand{\arraystretch}{1}
\caption{Ablation of context utilization in GCA on ReLoBlur.} \vspace{-3mm}
\label{tab:conditioning_ablation}
\begin{tabular}{l|cccc}
\toprule
\rowcolor{color2} Conditioning & DISTSw$\downarrow$ & LPIPSw$\downarrow$ & DEPD$\downarrow$ & FID$\downarrow$ \\
\midrule
w/o text stream & 0.1654 & 0.2164 & 0.1457 & 29.8031 \\
Window-center token & 0.0911 & 0.1465 & 0.0895 & 19.5859 \\
Global mean token & 0.0812 & 0.1265 & 0.0697 & 16.3458 \\
From window & 0.0789 & 0.1231 & 0.0659 & 15.3192 \\
From full image & \textbf{0.0779} & \textbf{0.1221} & \textbf{0.0652} & \textbf{15.0871} \\
\bottomrule
\end{tabular} \vspace{-5mm}

\end{table}

\paragraph{Context utilization in GCA.}
Table~\ref{tab:conditioning_ablation} examines context for local restoration on ReLoBlur. Removing the text stream substantially degrades performance. Among single-token conditions, the global mean token outperforms the scan feature nearest the window center. It improves DISTSw from 0.0911 to 0.0812, suggesting that image-wide information benefits local restoration. We then compare GCA conditions constructed from scan features within the restoration window or across the full image. Both outperform the single-token alternatives, indicating the benefit of retaining a richer context representation. Extending the feature source to the full image reduces DISTSw from 0.0789 to 0.0779 and FID from 15.3192 to 15.0871. These results suggest that GCA uses information beyond the current window to support local detail reconstruction.

\vspace{-1mm}
\section{Conclusion}
\vspace{-1mm}
We propose LoCoFlow, a one-step framework built on a pretrained flow model for high-resolution local motion deblurring. It reuses shallow restoration features to localize blur and extract global context, concentrating the main computation on blurred regions. GCA aggregates global context through local visual queries and predefined text queries to guide local structure and detail reconstruction. The framework allows users to adjust processing regions, providing flexible control and helping improve local restoration quality. We further propose DEPD, which measures edge consistency using the KL divergence between edge probability distributions extracted from sharp reference and restored images. Experiments on ReLoBlur and OMoBlur demonstrate that LoCoFlow improves perceptual quality and recovers sharper object contours and finer texture details. Results on real-world high-resolution images demonstrate its practical applicability. Evaluation also shows that DEPD outperforms the compared metrics in blur severity ranking and agreement with human preferences, supporting its use as a complementary measure of deblurring quality.

\section*{Acknowledgements}
This paper uses the ReLoBlur dataset (\url{https://leiali.github.io/ReLoBlur_homepage/}), the OMoBlur dataset (\url{https://yudingchuan.github.io/OMoBlur_homepage/}), Condformer (\url{https://github.com/BNU-ERC-ITEA/Condformer}), and IQA-PyTorch (\url{https://github.com/chaofengc/IQA-PyTorch}). We acknowledge the OMoBlur-NC-RFD v1.0 license. The authors confirm that the use of these datasets, models, and code in this work is limited to academic research purposes and has not involved any commercial activities.

{
    \small
    \bibliographystyle{ieeenat_fullname}
    \bibliography{main}
}

\end{document}